\documentclass[10pt]{article}
\usepackage[T1]{fontenc}
\usepackage[utf8]{inputenc}
\usepackage{microtype,helvet,longtable}
\usepackage[dvipsnames]{xcolor}
\usepackage{graphicx}

\usepackage{amsmath}
\usepackage{amssymb}
\usepackage{graphicx}
\usepackage{breqn}
\usepackage{subcaption}

\usepackage[font={footnotesize}]{caption}
\usepackage{xspace}
\usepackage[dvipsnames]{xcolor}
\usepackage{wrapfig}
\usepackage{relsize}

\usepackage{algorithm}
\usepackage{algcompatible}

\algnewcommand\algorithmicto{\textbf{to}}
\algnewcommand\RETURN{\State \textbf{return} }

\usepackage{hyperref}
\usepackage[capitalise]{cleveref}

\usepackage{array} 
\usepackage{tabularx}
\usepackage{multirow, makecell}
\usepackage{multicol}
\usepackage{booktabs}
\usepackage{pifont} 

\usepackage[
  separate-uncertainty = true,
  multi-part-units = repeat
]{siunitx}

\usepackage[hang,flushmargin]{footmisc}
\usepackage{url}

\usepackage[export]{adjustbox}

\usepackage{soul}

\usepackage{tablefootnote}

\usepackage[backend=biber,style=authoryear,maxcitenames=2,mincitenames=1,maxbibnames=3,minbibnames=3,giveninits=true,uniquename=init,doi=true,url=true]{biblatex}
\DeclareNameAlias{sortname}{given-family}
\DeclareFieldFormat*{title}{\mkbibemph{#1}}

\let\cite\parencite
\usepackage{humanoiddojo_style}
\hypersetup{colorlinks=true,linkcolor=DojoLink,citecolor=DojoLink,urlcolor=DojoLink,
  pdftitle={HumanoidDojo: A Comprehensive Humanoid Loco-Manipulation Benchmark for Whole-Body Coordination and Long-Horizon Tasks}}
\usepackage{fontawesome5}
\usepackage{hyperref}
\usepackage{tcolorbox}

\definecolor{DojoLinkBlue}{HTML}{4B6679}
\definecolor{DojoNoteBackground}{HTML}{F1F6FD}

\newcommand{\DojoHFIcon}{%
    \IfFileExists{figures/huggingface-logo.png}{%
        \raisebox{-0.15em}{%
            \includegraphics[height=1.05em]{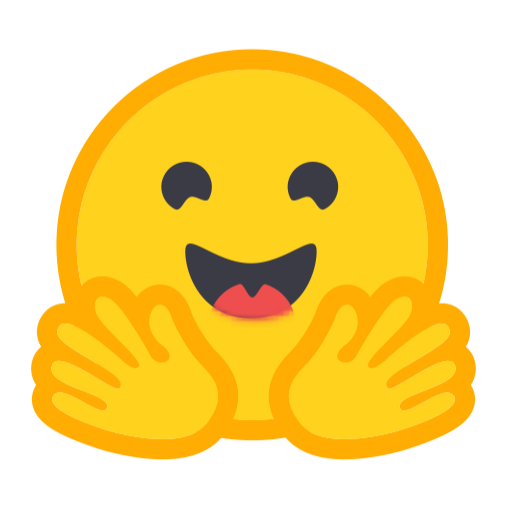}%
        }%
    }{\faIcon{smile}}%
}

\usepackage{authblk}
\fancypagestyle{firststyle}{%
  \fancyhf{}%
  \fancyhead[L]{\includegraphics[height=18pt]{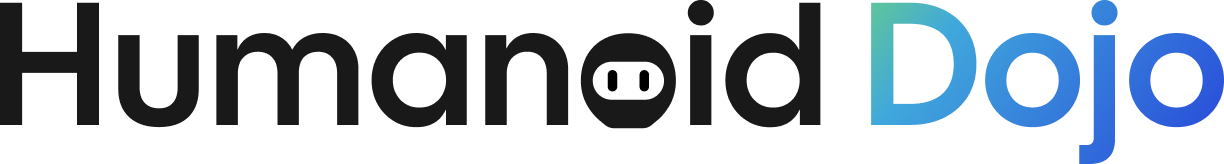}}%
  \fancyhead[R]{{\normalfont\itshape\fontsize{8}{10}\selectfont\number\year-\number\month-\number\day}}%
  \fancyfoot[R]{\footnotesize\thepage}%
}

\makeatletter
\renewcommand{\maketitle}{%
  \thispagestyle{firststyle}%
  \vskip2em%
  {\raggedright\color{DojoInk}\bfseries\fontsize{17}{20}\selectfont\@title\par}%
  \vskip1.2em
  {\raggedright\@author\par}%
}
\makeatother
\begin{document}
\title{HumanoidDojo: A Comprehensive Humanoid Loco-Manipulation Benchmark for Whole-Body Coordination and Long-Horizon Tasks}
\makeatletter
\long\def\@author{%
\normalsize
\linespread{1.25}\selectfont
{\setlength{\tabcolsep}{6pt}
\linespread{1.0}\selectfont
\renewcommand{\arraystretch}{1.25}
\noindent
\resizebox{\linewidth}{!}{%
\begin{tabular}{@{}lccccr@{}}

\textbf{Erxin Guo}\textsuperscript{1,2,*,\S} &
\textbf{Jiaxu Kang}\textsuperscript{1,3,*,\S} &
\textbf{Yucheng Huang}\textsuperscript{1,*,\S} &
\textbf{Jiangbo Pei}\textsuperscript{1,*,\S,\textdaggerdbl} &
\textbf{Feifan Wen}\textsuperscript{1,\S} &
\textbf{Senrong Chen}\textsuperscript{4,\S} \\

\textbf{Maosheng Sun}\textsuperscript{1,\S} &
\textbf{Yujie Wei}\textsuperscript{1,\S} &
\textbf{Zerong Guan}\textsuperscript{1} &
\textbf{Kaiyang Li}\textsuperscript{1} &
\textbf{Xuhua Song}\textsuperscript{1} &
\textbf{Wenxun Zheng}\textsuperscript{1} \\

\textbf{Shangchen Zhou}\textsuperscript{5} &
\textbf{Guiping Cao}\textsuperscript{2} &
\textbf{Weili Guan}\textsuperscript{1,3} &
\textbf{Ruiheng Zhang}\textsuperscript{6} &
\textbf{Xiu Su}\textsuperscript{7} &
\textbf{Xiaoxiao Long}\textsuperscript{8} \\

\textbf{Qiang Zhang}\textsuperscript{9} &
\textbf{Sicheng Zhao}\textsuperscript{4} &
\textbf{Xiaobo Xia}\textsuperscript{9} &
\textbf{Jufeng Yang}\textsuperscript{10} &
\textbf{Bo Zhao}\textsuperscript{11} &
\textbf{Tongliang Liu}\textsuperscript{12} \\

\textbf{Liang Lin}\textsuperscript{13} &
\textbf{Cewu Lu}\textsuperscript{11} &
\textbf{Yihong Gong}\textsuperscript{14} &
\textbf{Tianmiao Wang}\textsuperscript{15} &
\textbf{Shuo Yang}\textsuperscript{1,\textdagger} &
\\

\end{tabular}%
}
\par
}

{\footnotesize
\normalfont\bfseries
\renewcommand{\arraystretch}{1.25}
\setlength{\tabcolsep}{0pt}

\noindent
\resizebox{\linewidth}{!}{%
\begin{tabular}{@{}l@{}}

\textsuperscript{1}Harbin Institute of Technology, Shenzhen
\hspace{0.7em}
\textsuperscript{2}PengCheng Laboratory
\hspace{0.7em}
\textsuperscript{3}Shenzhen Loop Area Institute
\hspace{0.7em}
\textsuperscript{4}Tsinghua University
\hspace{0.7em}
\textsuperscript{5}Imperial College London
\\

\textsuperscript{6}Beijing Institute of Technology
\hspace{0.7em}
\textsuperscript{7}Central South University
\hspace{0.7em}
\textsuperscript{8}Nanjing University
\hspace{0.7em}
\textsuperscript{9}University of Science and Technology of China
\hspace{0.7em}
\textsuperscript{10}Nankai University
\\

\textsuperscript{11}Shanghai Jiao Tong University
\hspace{0.7em}
\textsuperscript{12}The University of Sydney
\hspace{0.7em}
\textsuperscript{13}Sun Yat-sen University
\hspace{0.7em}
\textsuperscript{14}Xi'an Jiaotong University
\hspace{0.7em}
\textsuperscript{15}Beihang University

\end{tabular}%
}
\par

\vspace{5pt}

\textsuperscript{*}Equal contribution
\quad \textsuperscript{\S}Core contributors
\quad \textsuperscript{\textdaggerdbl}Project lead
\quad \textsuperscript{\textdagger}Corresponding author
}%
}
\maketitle

\begingroup
\setlength{\parskip}{0pt}
\setlength{\intextsep}{4pt}

\vspace{6pt}

{\centering
  \noindent
  \includegraphics[width=\textwidth]{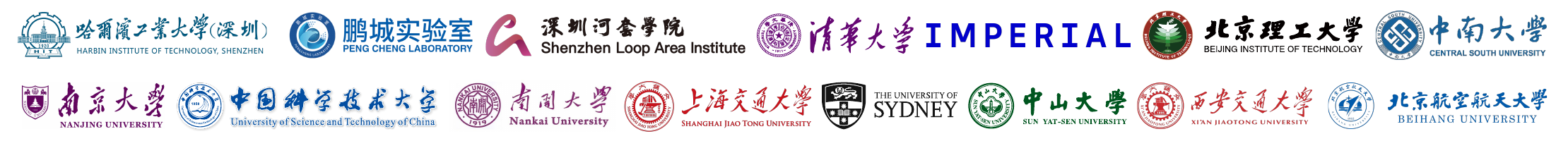}\par
}

\vspace{10pt}

{\normalfont\small
  \linespread{1.0}\selectfont
  \centering
  \definecolor{ResourceBlue}{HTML}{0066FF}
  \color{black}
  \noindent
  \faIcon{globe}\,
  Project Page:
  \href{https://humanoiddojo.github.io/}
       {\textcolor{ResourceBlue}{HumanoidDojo}}
  \quad
  \textcolor{black}{\faIcon{github}}\,
  GitHub:
  \href{https://github.com/HumanoidDojo/HumanoidDojo-Benchmark}
       {\textcolor{ResourceBlue}{HumanoidDojo}}
  \quad
  \DojoHFIcon\,
  Hugging Face:
  \href{https://huggingface.co/datasets/HumanoidLab/HumanoidDojo-Scenes}
       {\textcolor{ResourceBlue}{HumanoidDojo}}
  \quad
  \textcolor[HTML]{D4A017}{\faIcon{trophy}}\,
  \href{https://humanoiddojo.github.io/leaderboard/}
       {\textcolor{ResourceBlue}{Leaderboard}}
  \par
}
\vspace{10pt}

\begin{figure}[H]
    \centering
    \includegraphics[
        width=\textwidth,
         height=\textheight, 
         keepaspectratio
    ]{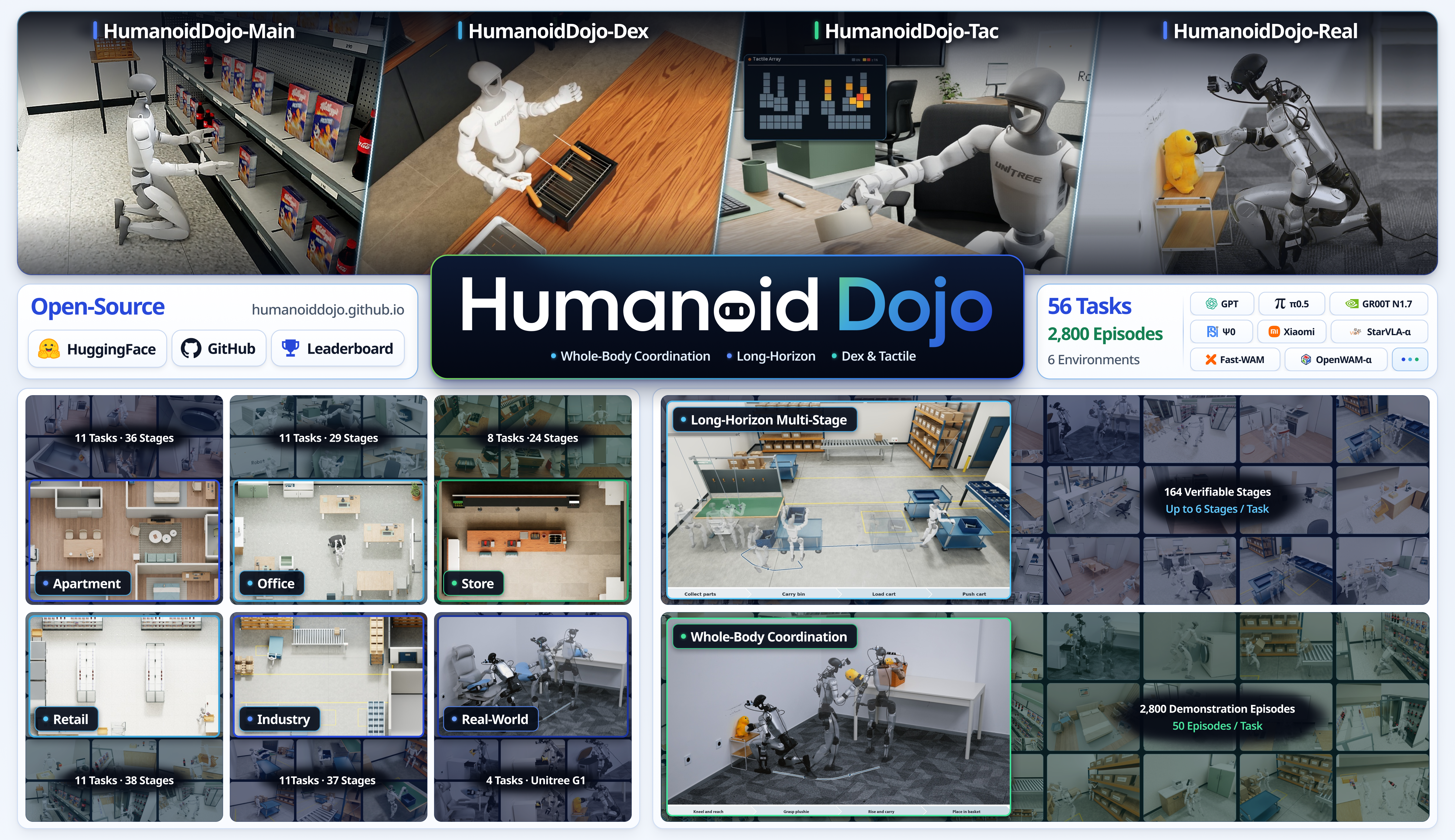}
    \caption{\textbf{Overview of HumanoidDojo.} HumanoidDojo is a comprehensive humanoid loco-manipulation benchmark with tasks derived directly from practical workflows, emphasizing long-horizon execution and whole-body coordination. The benchmark includes four evaluation settings: HumanoidDojo-Main covers 40 tasks across three difficulty levels in four realistic simulated environments; HumanoidDojo-Dex introduces four whole-body dexterous manipulation tasks using a 20-DoF hand; HumanoidDojo-Tac investigates tactile feedback across eight tasks; and HumanoidDojo-Real extends evaluation to four real-world tasks. We provide 2,800 whole-body teleoperation demonstrations and support the evaluation of VLA, WAM, and agentic policies.
}
    \label{fig:humanoiddojo-overview}
\end{figure}
\endgroup

\begin{DojoAbstract}
Despite significant advances in humanoid locomotion and manipulation, existing benchmarks primarily evaluate individual skills or their sequential compositions, overlooking the demands of whole-body coordination over long horizons. Hand dexterity and tactile perception, both central to human manipulation, also remain underrepresented. To address this gap, we introduce HumanoidDojo, a comprehensive humanoid loco-manipulation benchmark with tasks designed directly from practical workflows to preserve their inherent dependencies and physical constraints. HumanoidDojo consists of four evaluation settings. HumanoidDojo-Main includes 40 tasks across three difficulty levels in four realistic simulated environments, with diverse challenges in long-horizon execution and whole-body coordination. To broaden the scope of evaluation, HumanoidDojo-Dex introduces four whole-body dexterous manipulation tasks using a 20-DoF hand, while HumanoidDojo-Tac investigates the role of tactile feedback across eight tasks. HumanoidDojo-Real further extends evaluation beyond simulation through four real-world tasks. Beyond overall task success, we provide a fine-grained evaluation protocol with stage-wise assessments of task progress. We systematically benchmark representative VLA, WAM and agentic policies, establishing baselines and characterizing the capabilities and limitations of existing approaches. The datasets and source code are publicly available on the project website.\par

\vspace{0.20cm}

\begin{tcolorbox}[
    colback=DojoNoteBackground,
    colframe=DojoLinkBlue!55,
    boxrule=0.5pt,
    arc=3pt,
    left=8pt,
    right=8pt,
    top=6pt,
    bottom=6pt,
    before skip=0pt,
    after skip=0pt,
    fontupper=\small
]
\textcolor{DojoLinkBlue}{\textbf{Open Research Initiative.}}
HumanoidDojo is a non-commercial academic initiative dedicated to advancing humanoid loco-manipulation. We support fair and transparent evaluation, reproducible research, and open collaboration across the global robotics community.
\end{tcolorbox}
\end{DojoAbstract}


\section{Introduction}
Loco-manipulation tasks remain a major challenge in humanoid robotics. Recent developments in whole-body motion controllers~\cite{sonic,scalebfm,supermimic}, vision-language-action (VLA) models~\cite{grootn1,pi05,wholebodyvla}, and world-action models (WAMs)~\cite{lingbotva,openwam,motionwam,omega0} have substantially improved humanoid loco-manipulation capabilities. Systematic evaluation is therefore essential for understanding how these advances translate into task performance. General-purpose manipulation benchmarks~\cite{libero,robocasa,behavior1k,robotwin2,robodojo} assess diverse manipulation capabilities, while humanoid benchmarks~\cite{humanoidbench,humanoidarena,simple,openhlm,locomanilab} extend evaluation to locomotion and whole-body interaction. However, existing humanoid loco-manipulation benchmarks mainly focus on atomic manipulation skills and extend task horizons by sequencing predefined skills, rather than deriving them from practical workflows.
This paradigm has two key limitations. First, predefined skill compositions do not necessarily require whole-body coordination, as upper- and lower-body control can remain decoupled. Second, such compositions may fail to fully capture the task dependencies inherent in practical long-horizon tasks. 
In addition, despite the central role of hand dexterity and tactile perception in human manipulation, existing humanoid benchmarks rarely incorporate both into their evaluation.

To address these gaps, we introduce \textbf{HumanoidDojo}, a humanoid loco-manipulation benchmark with tasks designed directly from practical workflows, emphasizing whole-body coordination over long horizons. Beyond general loco-manipulation, HumanoidDojo extends evaluation to whole-body dexterous manipulation, tactile sensing, and real-world performance. As illustrated in Figure~\ref{fig:humanoiddojo-overview}, the benchmark comprises four evaluation settings. 

\textbf{HumanoidDojo-Main.} HumanoidDojo-Main consists of 40 tasks across four realistic environments: an apartment, an office, a retail store, and an industrial facility. These tasks are organized into three difficulty levels: Basic Loco-Manipulation (BLM), Extended Loco-Manipulation (ELM), and Coupled Loco-Manipulation (CLM). BLM focuses on basic loco-manipulation tasks, such as pick-and-place operations within a local workspace. ELM introduces additional demands on either whole-body coordination or long-horizon execution, whereas CLM requires both within a single workflow. Representative tasks include pressing a trash bin pedal with one foot while depositing an object by hand, kneeling to pick up an object before rising with it, and multi-stage warehouse delivery involving part collection, bimanual basket loading, and cart transportation.

\textbf{HumanoidDojo-Dex.} Existing humanoid loco-manipulation benchmarks primarily use lower-DoF hands such as Dex3-1. HumanoidDojo-Dex extends evaluation to more dexterous interactions through four dedicated tasks using the 20-DoF Wuji v1 hand. These tasks involve small and slender object manipulation and functional tool use, requiring coordination between precise finger movements and whole-body motion.

\textbf{HumanoidDojo-Tac.} Tactile perception is fundamental to human manipulation, providing contact information that complements vision. Motivated by this, HumanoidDojo-Tac includes eight tactile-enabled whole-body loco-manipulation tasks with varying dexterity requirements, enabling systematic investigation of how tactile feedback influences policy performance across different manipulation demands.

\textbf{HumanoidDojo-Real.} To extend evaluation beyond simulation, we design four real-world tasks with varying demands on whole-body coordination. Transferring a cushion from a table to a chair and opening a drawer to retrieve a doll emphasize coordinated whole-body object manipulation. Foot-operated waste disposal and kneeling to collect a doll and lift the loaded basket further challenge policies to make consistent decisions and maintain stable whole-body coordination throughout long-horizon physical interactions.

To support policy evaluation, HumanoidDojo provides 2,800 whole-body teleoperation demonstrations. Beyond overall task success, we establish a fine-grained evaluation protocol with weighted stage-wise scores accounting for stage completion, enabling detailed analysis of task progress. We systematically benchmark representative VLA, WAM and agentic policies, with further studies on whole-body dexterous manipulation and tactile feedback, as well as real-world experiments. Our main contributions are summarized as follows:

- We introduce HumanoidDojo, a humanoid loco-manipulation benchmark with a main set of 40 tasks designed directly from practical workflows, systematically introducing challenges in long-horizon execution and whole-body coordination.

- We broaden the scope of humanoid loco-manipulation evaluation through additional whole-body dexterous manipulation tasks and tactile-enabled interactions. We also introduce real-world scenarios to extend evaluation beyond simulation.

- We establish a fine-grained evaluation protocol that complements overall task success with weighted stage-wise scores accounting for stage completion.

- We conduct extensive evaluations of existing humanoid loco-manipulation approaches on HumanoidDojo, establishing benchmark baselines and systematically analyzing their capabilities and limitations to inform future humanoid policy development.
\section{Related Work}

\subsection{Humanoid Loco-Manipulation Policies and Control}

Humanoid loco-manipulation requires the coordination of high-level policy learning and low-level whole-body control. At the control level, ExBody~\parencite{exbody} combines upper-body motion tracking with velocity-controlled locomotion, while BeyondMimic~\parencite{beyondmimic} extends motion tracking toward task-directed control. SONIC~\parencite{sonic} and ScaleBFM~\parencite{scalebfm} further scale whole-body motion tracking, whereas SuperMimic~\parencite{supermimic} improves training efficiency through differentiable dynamics.

At the policy level, vision-language-action (VLA) models, including GR00T N1~\parencite{grootn1}, $\pi_{0.5}$~\parencite{pi05}, and Gemini Robotics~\parencite{geminirobotics}, advance general-purpose robotic action generation. Recent humanoid-oriented models, such as WholeBodyVLA~\parencite{wholebodyvla}, $\Psi_0$~\parencite{psi0}, $\lambda_0$~\parencite{lambda0}, and OpenHLM~\parencite{openhlm}, extend these capabilities to whole-body loco-manipulation. In parallel, world-action models (WAMs), including LingBot-VA~\parencite{lingbotva}, OpenWAM~\parencite{openwam}, and DreamZero~\parencite{dreamzero}, explore action generation through learned visual dynamics. More recent approaches, including DiT4DiT~\parencite{dit4dit}, MotionWAM~\parencite{motionwam}, WB-WAM~\parencite{wbwam}, and $\omega_0$~\parencite{omega0}, further investigate world-action modeling for robotic control and humanoid loco-manipulation. These developments motivate systematic evaluation of diverse policies under whole-body control constraints and long-horizon task requirements.

\subsection{Benchmarks for Robotic Manipulation and Humanoid Loco-Manipulation}

General-purpose manipulation benchmarks address diverse aspects of robotic capabilities. LIBERO~\parencite{libero} investigates knowledge transfer, while RoboCasa~\parencite{robocasa} and BEHAVIOR-1K~\parencite{behavior1k} provide diverse testbeds for household manipulation and long-horizon everyday activities. RoboTwin 2.0~\parencite{robotwin2} emphasizes scalable data generation and domain randomization for robust bimanual manipulation, whereas RoboDojo~\parencite{robodojo} extends evaluation to unified simulation and real-world settings.

Humanoid-specific benchmarks further address the challenges of locomotion and whole-body interaction. HumanoidBench~\parencite{humanoidbench} evaluates locomotion and whole-body manipulation, while HumanoidArena~\parencite{humanoidarena} focuses on interactions requiring lower-body coordination and balance. SIMPLE~\parencite{simple} provides an integrated simulation platform for humanoid loco-manipulation, and OpenHLM~\parencite{openhlm} presents an empirical framework for learning whole-body humanoid loco-manipulation. More recent benchmarks have expanded the evaluation of humanoid loco-manipulation across diverse tasks and policy settings~\parencite{locomanilab,locoman,humano}.

HumanoidDojo complements these benchmarks with tasks drawn from everyday workflows. Their interdependent stages require whole-body coordination and long-horizon decision-making. Three additional settings further extend the evaluation to five-finger dexterous manipulation, tactile feedback, and performance on real humanoid robots.

\section{HumanoidDojo Benchmark}

\begin{figure*}[t]
    \centering
    \includegraphics[
        width=\textwidth,
        keepaspectratio
    ]{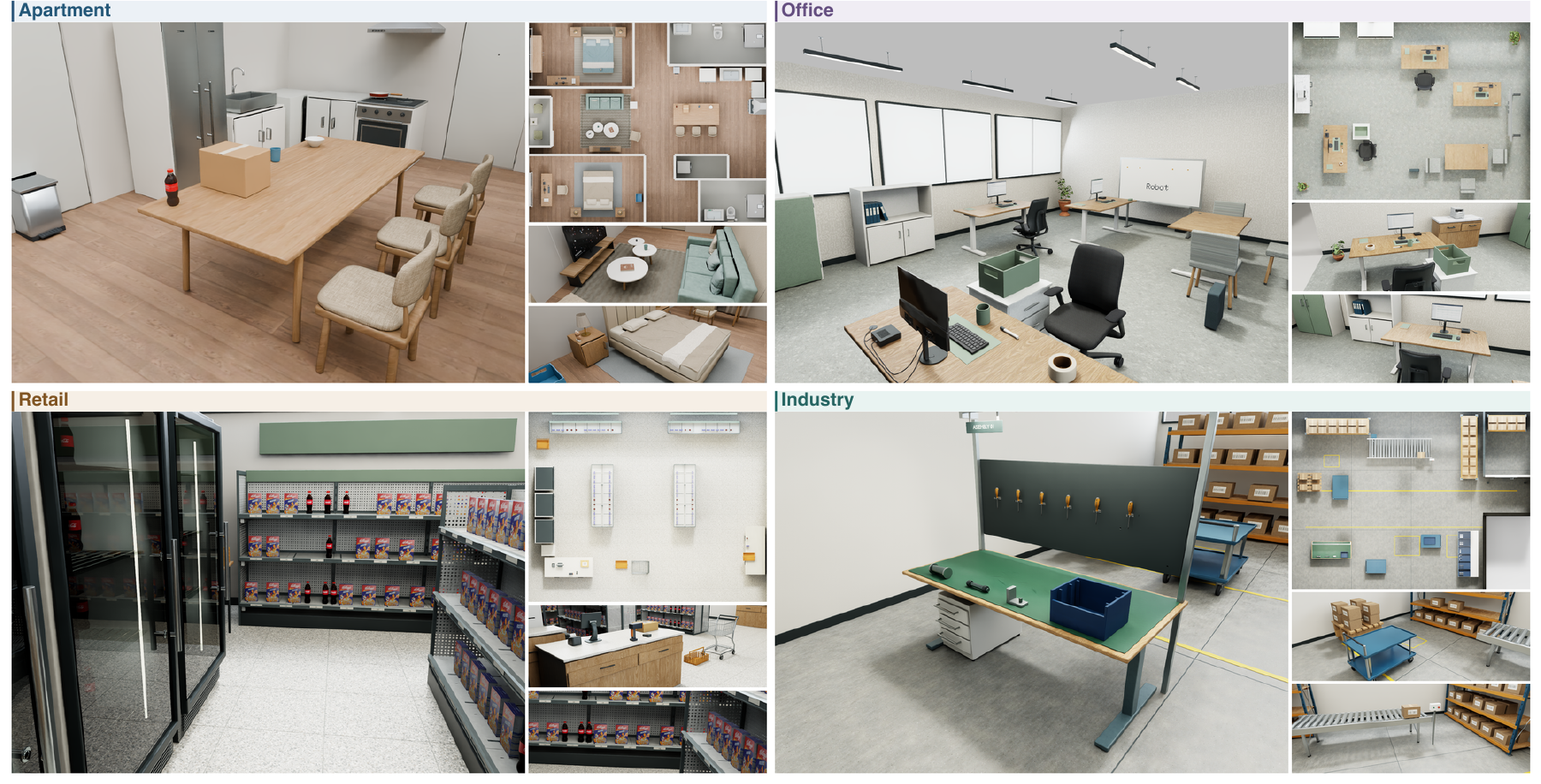}
    \caption{\textbf{HumanoidDojo-Main Scene Overview.}
    The four environments are the apartment (top left),
    office (top right), retail store (bottom left), and
    industrial facility (bottom right).
    Each panel pairs a top-down view of the environment with
    perspective views of representative work areas.}
    \label{fig:scene_overview}
\end{figure*}

HumanoidDojo provides a comprehensive framework for evaluating humanoid loco-manipulation across four settings. HumanoidDojo-Main includes 40 tasks spanning four environments and three difficulty levels, with progressively greater demands on whole-body coordination and long-horizon execution. HumanoidDojo-Dex extends evaluation to whole-body dexterous manipulation with a 20-DoF five-finger hand (Wuji v1), while HumanoidDojo-Tac incorporates the  tactile feedback. For the three simulation settings, we provide a unified evaluation protocol that combines binary task success with weighted stage-wise progress scores. HumanoidDojo-Real extends evaluation beyond simulation to real-world loco-manipulation tasks.

\subsection{HumanoidDojo-Main}
\label{sec:task_design}

HumanoidDojo-Main consists of 40 tasks across four realistic application environments: an apartment, an office, a retail store, and an industrial facility, extending beyond conventional household settings to commercial and industrial workflows. 
The apartment spans approximately $138.2\mathrm{m}^2$, with five rooms and eight functional areas, while the primary workspaces in the other three environments cover approximately $50$--$100\mathrm{m}^2$. These spatial layouts support diverse object interactions and cross-area loco-manipulation. An overview of the four environments is provided in Figure~\ref{fig:scene_overview}.

\begin{figure*}[t]
    \centering
    \includegraphics[
        width=\textwidth,
        height=0.75\textheight,
        keepaspectratio
    ]{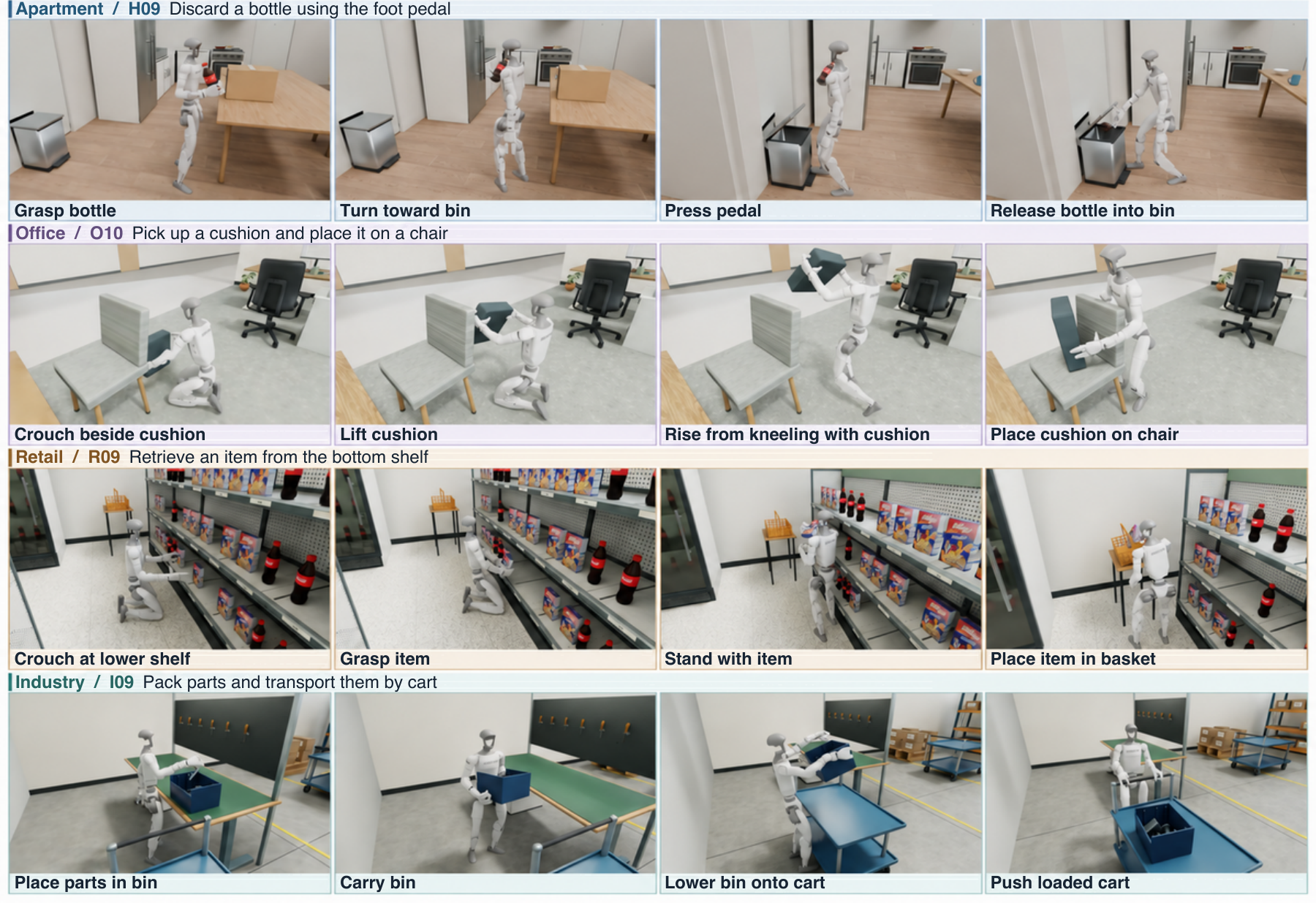}
    \caption{\textbf{Whole-Body Coordination in HumanoidDojo-Main.}
    Representative expert trajectories illustrate coordinated whole-body execution across interdependent task stages, including posture
    transitions, object manipulation, and transportation.}
    \label{fig:whole_body_coordination}
\end{figure*}

Each task represents a complete workflow driven by a practical goal, requiring tightly coupled whole-body coordination rather than a simple sequence of independent motor skills.  We categorize the 40 tasks into three difficulty levels based on their execution complexity: \textbf{Basic Loco-Manipulation} (BLM, 12 tasks), \textbf{Extended Loco-Manipulation} (ELM, 20 tasks), and \textbf{Coupled Loco-Manipulation} (CLM, 8 tasks), with increasing demands on whole-body coordination and long-horizon execution. Appendix~\ref{appendix:task&scene} lists all tasks and provides the ID and detailed instructions for each. And the detailed criteria for each task group are described below.

\paragraph{Basic Loco-Manipulation (BLM).}
BLM tasks assess grasping, lifting, and placing objects within a local workspace. Representative tasks include bimanual box lifting (H01), marker pickup (O03), and irregular-object placement (I03). Appendix~\ref{appendix:task&scene} illustrates these tasks and lists all task IDs with their corresponding descriptions.

\paragraph{Extended Loco-Manipulation (ELM).}
ELM tasks introduce either whole-body coordination or extended loco-manipulation. Representative examples span cross-area object transportation (H07), bending to interact with low-positioned objects (H06, R07), and furniture pushing (O07). Appendix~\ref{appendix:task&scene} illustrates these tasks and lists all task IDs with their corresponding descriptions.

\paragraph{Coupled Loco-Manipulation (CLM).}
CLM tasks jointly require whole-body coordination and long-horizon execution, challenging policies to sustain coordinated movements across interdependent stages where earlier actions constrain subsequent ones. In H09, the robot must maintain balance while coordinating foot-pedal operation with object disposal (Figure~\ref{fig:whole_body_coordination}). In I09, the same challenge extends across a longer sequence: loading the parts prepares the basket for transfer, and placing the basket on the cart enables the final transportation stage (Figure~\ref{fig:humanoiddojo-overview}). 

Together, the three difficulty levels provide a systematic evaluation of policies under increasing demands for whole-body coordination and long-horizon execution.
\begin{figure}[t]
    \centering
    \includegraphics[width=\linewidth]{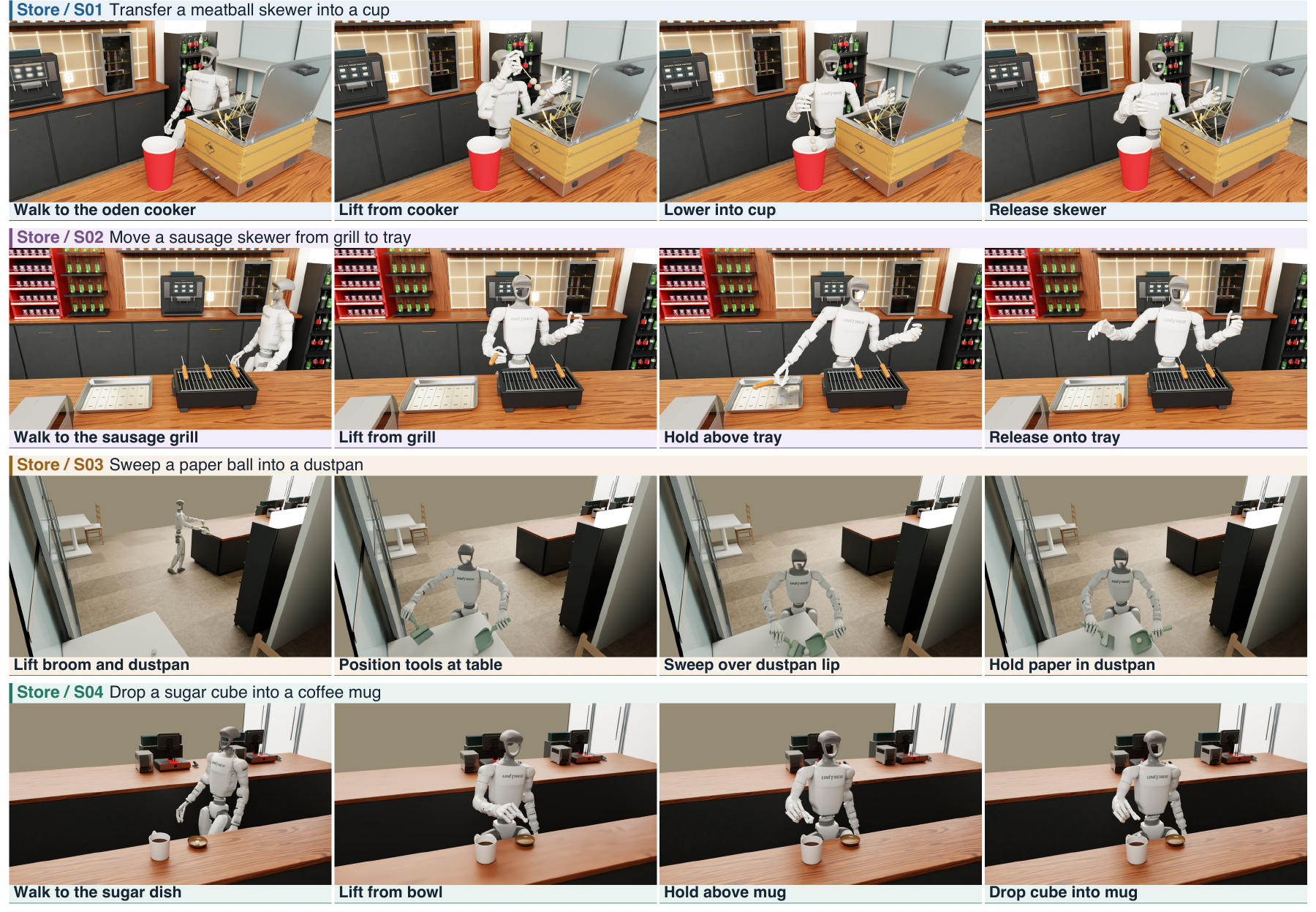}
    \caption{\textbf{Whole-Body Dexterous Manipulation in HumanoidDojo-Dex.} The four tasks involve slender-object manipulation, functional tool use, and precise small-object manipulation using the five-finger Wuji v1 hand.}
    \label{fig:Dex-loco-manipulation}
\end{figure}

\subsection{HumanoidDojo-Dex \& HumanoidDojo-Tac}\label{sec:hand_tactile_modeling}
HumanoidDojo-Dex extends evaluation to five-finger dexterous manipulation through four tasks using Wuji v1 hands, each with 20 degrees of freedom. S01 (Oden Skewer Transfer) requires grasping a designated meatball skewer by its bamboo stick and transferring it from an oden cooker into a red paper tube. S02 (Sausage Skewer Transfer) requires selecting the rightmost sausage skewer on a grill and placing it in a tray. S03 (Table Cleaning) requires picking up a dustpan with the left hand and a broom with the right, walking to a table, and sweeping a paper ball into the dustpan. S04 (Sugar Cube Transfer) requires a thumb–index pinch to transfer a sugar cube from a bowl into a coffee cup. Detailed task illustrations are provided in Figure \ref{fig:Dex-loco-manipulation}. These tasks assess complementary aspects of dexterous manipulation: S01 tests target selection and precise grasping of a slender object; S02 tests target selection, grasp stability during transfer, and controlled placement; S03 tests coordinated bimanual tool use and the transition from locomotion to manipulation; and S04 tests fine finger coordination and accurate placement of a small object. 

\begin{figure*}[!t]
    \centering
    \includegraphics[
        width=\textwidth,
        height=0.8\textheight,
        keepaspectratio
    ]{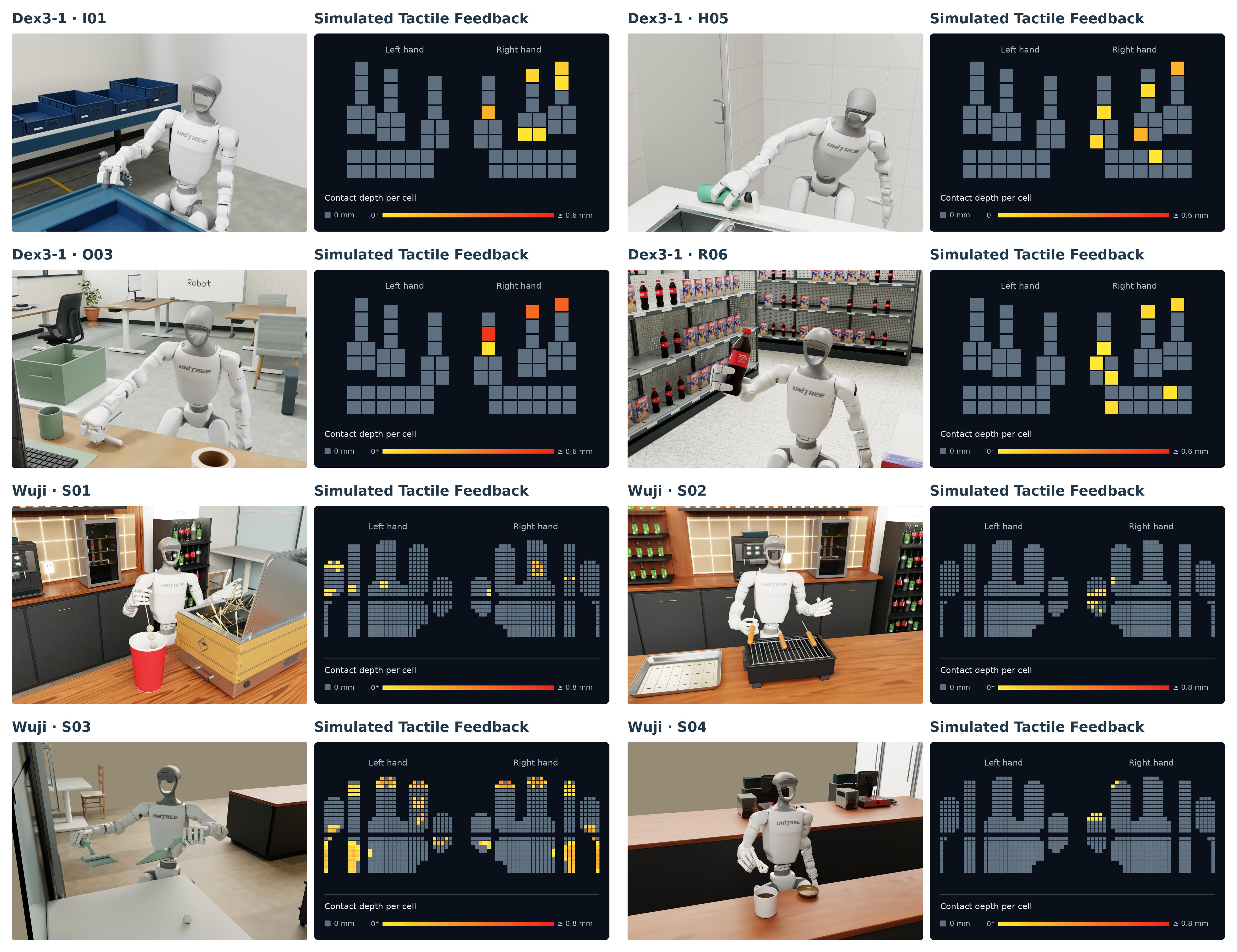}
    \caption{\textbf{HumanoidDojo-Tac Task Overview.}
    HumanoidDojo-Tac features eight loco-manipulation tasks with simulated tactile feedback in an apartment, an office, a retail space, an industrial facility, and a store.}
    \label{fig:dex_tac_overview}
    \vspace{-1.0cm}
\end{figure*}

HumanoidDojo-Tac investigates the role of tactile feedback in eight whole-body loco-manipulation tasks with varying dexterity demands, where our tasks from Humanoid-Main and Humanoid-Dex were reused, respectively (Figure~\ref{fig:dex_tac_overview}). To support HumanoidDojo-Tac, we generate contact-depth TacMaps for both Dex3-1 and Wuji Hand from MuJoCo contact geometry. For each valid hand--environment contact $c$, we transform the hand-side contact position into the local frame of its hand link. Its effective contact depth is
\begin{equation}
\delta_c = \max(0, m_c-d_c),
\label{eq:effective_contact_depth}
\end{equation}
where $d_c$ is the signed separation between the contacting surfaces and $m_c$ is the contact activation threshold stored in MuJoCo's \texttt{includemargin}. The resulting TacMap values are normalized by a fixed reference depth of $0.015\,\mathrm{m}$ and clipped to $[0,1]$.

\textbf{Dex3-1.}
Each hand has 33 virtual taxels arranged in nine surface regions, yielding a 66-dimensional TacMap for both hands. A valid hand--environment contact is assigned to at most one taxel using its link-local surface position and contact normal, subject to the spatial bounds and normal-orientation criteria of the sensor regions. When multiple contacts map to the same taxel, we retain the maximum effective depth:
\begingroup
\setlength{\abovedisplayskip}{4pt}
\setlength{\belowdisplayskip}{4pt}
\setlength{\abovedisplayshortskip}{2pt}
\setlength{\belowdisplayshortskip}{4pt}
\begin{equation}
T_q^{\mathrm{Dex3}}
=
\operatorname{clip}\!\left(
\frac{\max_{c\in\mathcal{C}_q}\delta_c}{0.015},
0,1
\right),
\label{eq:dex3_tacmap}
\end{equation}
\endgroup
where $\mathcal{C}_q$ contains the valid contacts assigned to taxel $q$. Taxels without valid contacts are set to zero.

\textbf{Wuji Hand.}
Each hand uses 643 surface sampling points mapped to a $24\times32$ TacMap with 431 valid pixels. For each valid contact, we select the three nearest sampling points on the contacting hand link. If that link has no directly assigned sampling points, we instead use candidate points on other links of the same finger, with distances evaluated in the world frame.

Let $r_{ck}$ denote the distance from the hand-side contact surface position to sampling point $k$, and let $r_{c,\min}$ denote the minimum distance among the candidate points. The selected points receive distance-weighted effective depths with
\begingroup
\setlength{\abovedisplayskip}{4pt}
\setlength{\belowdisplayskip}{4pt}
\setlength{\abovedisplayshortskip}{2pt}
\setlength{\belowdisplayshortskip}{4pt}
\begin{equation}
w_{ck}
=
\left(
\frac{\max(r_{c,\min},\epsilon)}
     {\max(r_{ck},\epsilon)}
\right)^2,
\qquad
\epsilon=10^{-4}\,\mathrm{m}.
\label{eq:wuji_tacmap_weights}
\end{equation}
\endgroup

The nearest point therefore receives unit weight; the weights
are not normalized to sum to one. Multiple contributions to
a sampling point are combined by taking their maximum.
The value of each valid pixel is then the mean depth of its
associated sampling points:
\begingroup
\setlength{\abovedisplayskip}{4pt}
\setlength{\belowdisplayskip}{4pt}
\setlength{\abovedisplayshortskip}{2pt}
\setlength{\belowdisplayshortskip}{4pt}
\begin{equation} 
D_k=\max_{c:\,k\in\mathcal{N}_3(c)} w_{ck}\delta_c, \quad T_{ij}^{\mathrm{Wuji}} = \operatorname{clip}\!\left( \frac{1}{0.015\,|\mathcal{P}_{ij}|} \sum_{k\in\mathcal{P}_{ij}}D_k, 0,1 \right), \label{eq:wuji_tacmap}
\end{equation}
\endgroup

where $\mathcal{N}_3(c)$ denotes the three selected sampling points and $\mathcal{P}_{ij}$ contains the sampling points associated with valid pixel $(i,j)$. We set $D_k=0$ for sampling points without contact contributions. Invalid pixels are set to zero. Both TacMaps represent effective geometric contact depth rather than contact force.

To incorporate tactile observations into humanoid policies, we encode the normalized contact-depth TacMaps using hand-specific input representations. For Dex3-1, the 33 taxel values of each hand are reshaped in their native order into a single-channel $3\times11$ array. This arrangement is a computational packing and does not represent a regular physical sensor grid. For Wuji Hand, each hand uses its single-channel $24\times32$ TacMap. Within each policy, a convolutional encoder shared between the left and right hands processes these inputs. Adaptive average pooling produces a $2\times2$ grid of 128-dimensional features per hand. A linear projection maps each feature to the policy-specific width $d_{\mathrm{tac}}$, and learned hand-identity and spatial embeddings are added, yielding eight tactile tokens per observation.

The tactile tokens condition action prediction through the target policy's native pathway. During training, tactile inputs are paired with the corresponding observations according to the dataset's frame-index and resampling conventions. At inference, the tactile observation supplied to each policy call conditions the predicted action sequence.
\begin{figure}[t]
    \centering
    \includegraphics[width=\linewidth]{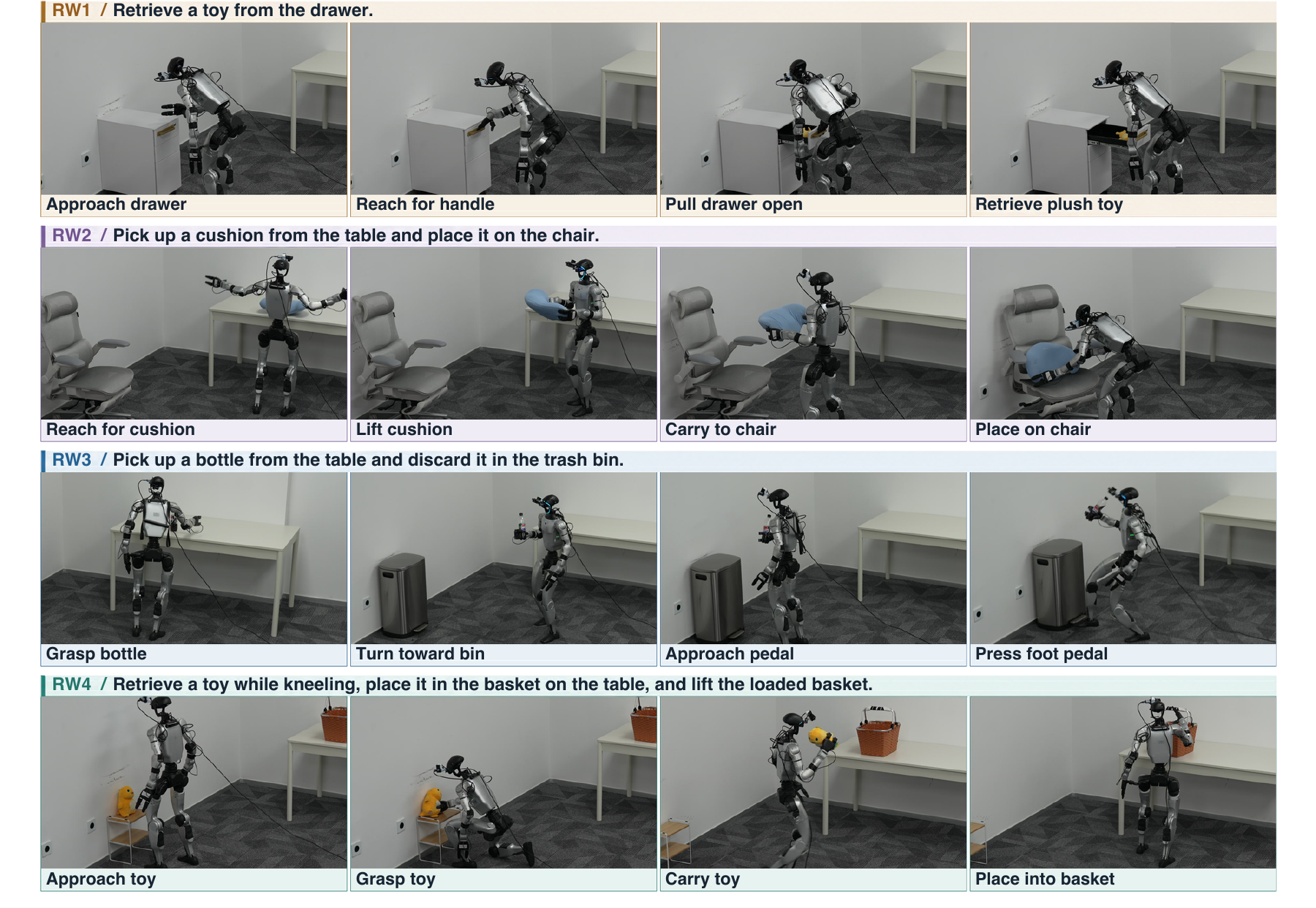}
    \caption{\textbf{Whole-Body Loco-Manipulation Tasks in HumanoidDojo-Real.} Each row shows four sequential frames from a robot task: RW1, opening a drawer and accessing a plush toy; RW2, placing a cushion on a chair; RW3,  carrying a bottle and pressing a bin pedal; and RW4, transferring a plush toy into a basket.}
    \label{fig:real-world-loco-manipulation}
\end{figure}

\subsection{HumanoidDojo-Real}
HumanoidDojo-Real extends the benchmark to four real-robot tasks that place different demands on whole-body coordination (Figure~\ref{fig:real-world-loco-manipulation}). Drawer retrieval and cushion transfer emphasize object manipulation with modest demands on lower-body coordination. Foot-operated waste disposal adds coordinated leg and hand actions, while toy retrieval followed by basket lifting requires kneeling and rising across stages. We evaluate policies on a Unitree G1 equipped with a ZED Mini stereo camera, following the head-camera configuration of TWIST2~\cite{twist2}. Policies use a single head-mounted RGB view and proprioceptive observations to generate whole-body motion commands. Each task has its own completion criterion, and trials involve manual resets and safety supervision. Because the real-robot tasks have no one-to-one simulated counterparts, this setting assesses performance on physical tasks rather than transfer on matched tasks.

\subsection{Comprehensive Evaluation Protocol}

HumanoidDojo tasks involve tightly coupled stages, where
earlier decisions about grasping, body posture, and object
placement can affect subsequent execution. Since final task
success alone cannot fully reflect the execution process,
we divide each task into verifiable stages based on its
functional objectives and execution requirements.
Our evaluation protocol assesses both overall task
completion and stage-wise progress, enabling fine-grained
analysis of policy performance.

For task $\tau$ with $N_{\tau}$ scoring stages, let
$c_i^{(r)}\in\{0,1\}$ indicate whether stage $i$ has been
completed during evaluation episode $r$.
Task success is indicated by
$y_{\tau}^{(r)}\in\{0,1\}$ and requires all mandatory
stages to have been completed, the final goal state to
hold at termination, and all task-specific operational
constraints to be satisfied. Stage dependencies,
geometric tolerances, and holding durations are fixed
before evaluation.

Let $d_i$ and $k_i$ denote the predefined difficulty
and importance weights of stage $i$, respectively.
Its normalized weight $w_i$ and the episode-level progress
score (PS) are defined as
\begingroup
\setlength{\abovedisplayskip}{4pt}
\setlength{\belowdisplayskip}{4pt}
\setlength{\abovedisplayshortskip}{2pt}
\setlength{\belowdisplayshortskip}{4pt}
\begin{equation}
w_i=
\frac{d_i k_i}
{\sum_{j=1}^{N_{\tau}}d_j k_j},
\qquad
PS^{(r)}(\tau)
=
100\sum_{i=1}^{N_{\tau}}w_i c_i^{(r)}.
\label{eq:progress_score}
\end{equation}
\endgroup
A completed stage contributes $100w_i$ points, while
an incomplete stage contributes zero. Each stage is
credited at most once per episode. Completed-stage
credit is retained if the overall task subsequently
fails. The progress score ranges from 0 to 100,
while full task success is evaluated separately.

We evaluate each policy over $M=20$ episodes per task.
For each task, we report the mean progress score and
task success rate (SR):
\begingroup
\setlength{\abovedisplayskip}{4pt}
\setlength{\belowdisplayskip}{4pt}
\setlength{\abovedisplayshortskip}{2pt}
\setlength{\belowdisplayshortskip}{4pt}
\begin{equation}
PS(\tau)
=
\frac{1}{M}\sum_{r=1}^{M}
PS^{(r)}(\tau),
\qquad
\mathrm{SR}(\tau)
=
\frac{1}{M}\sum_{r=1}^{M}y_{\tau}^{(r)}.
\label{eq:task_average_scores}
\end{equation}
\endgroup
Here, $r$ indexes evaluation episodes. Both successful
and unsuccessful episodes are included in these
averages, and SR is reported as a percentage. 
By recording stage completion alongside final task
success, the protocol quantifies partial progress
and identifies the stages at which policies struggle.

\section{Simulation Platform}
\label{sec:simulation_platform}
The HumanoidDojo simulation platform integrates a physics engine for closed-loop execution with a dedicated rendering engine for realistic visual observations. It supports the collection of multimodal demonstrations containing whole-body motion commands, joint states, and RGB observations, with tactile maps additionally generated for tactile-enabled tasks.

\subsection{Simulation Platform Setup}
\label{sec:scene_design}

\begin{figure*}[t]
    \centering
    \includegraphics[width=\textwidth]{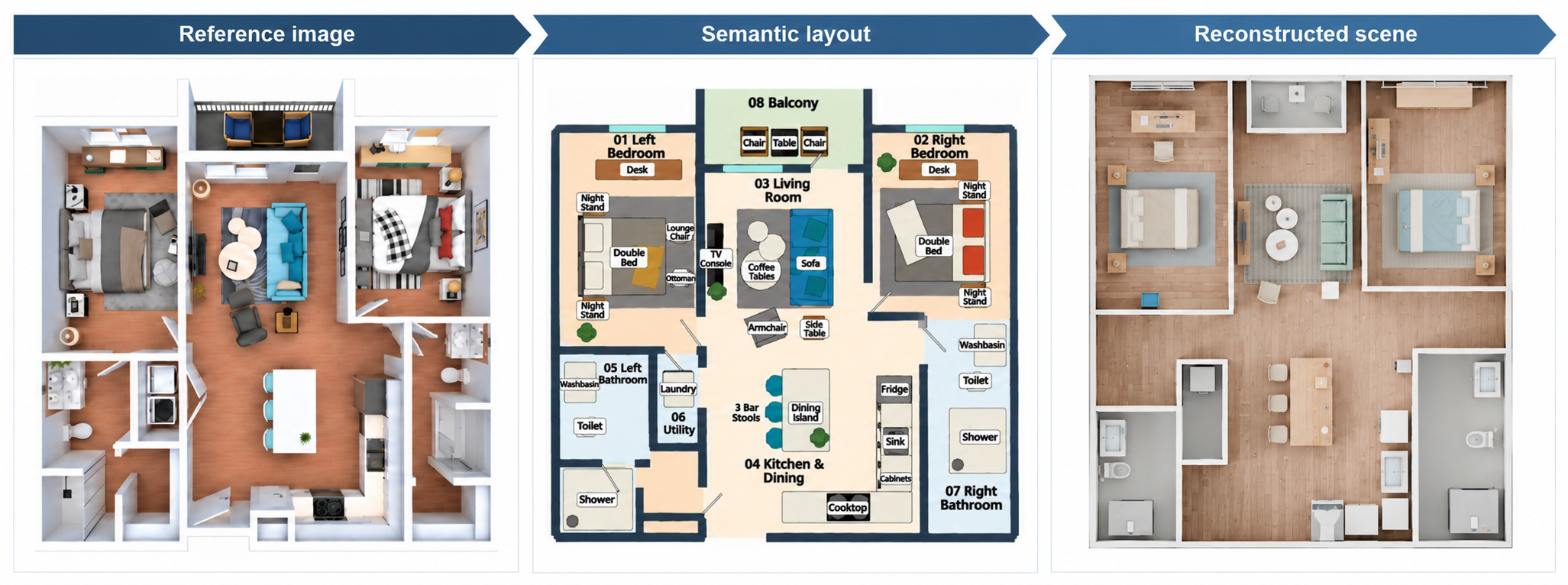}
    \caption{\textbf{Scene Construction Pipeline.} Object semantics, spatial layouts, and material attributes are extracted from reference images to guide scene modeling in Blender. The resulting assets are prepared for physical simulation in MuJoCo and visual rendering in Isaac Sim.}
    \label{fig:scene_construction}
\end{figure*}

HumanoidDojo provides four application-oriented environments: an apartment, an office, a retail store, and an industrial facility, each containing ten tasks across distinct functional areas. As illustrated in Figure~\ref{fig:scene_construction}, our scene construction pipeline begins by extracting object semantics, spatial relationships, and material attributes from reference images using GPT-6 Astra. Guided by this information, we construct scene layouts and 3D assets in Blender~\cite{blender}.

To support realistic physical interactions, we model task-relevant geometry and functional features, including articulated doors, swivel casters, foot-operated mechanisms, and erasable writing surfaces. Each scene has corresponding representations in MuJoCo~\cite{todorov2012mujoco} and Isaac Sim~\cite{isaacsim}, aligned in object identities, coordinate frames, and initial layouts. MuJoCo models physical properties and collision geometry, and computes robot dynamics and contacts under low-level motion control. During execution, its joint states and object poses are synchronized to the visual meshes and materials in Isaac Sim for camera rendering, without running a second physics simulation.

\subsection{Humanoid and Sensor Configuration}
\label{sec:humanoid_configuration}

We construct the simulated humanoid from the official Unitree G1 URDF, retaining 29 actuated body degrees of freedom: six per leg, seven per arm, and three at the waist. The same body is equipped with either the three-finger Dex3-1 hand, with seven actuated DoF per hand, or the five-finger Wuji Hand v1, with 20 actuated DoF per hand. This shared body configuration keeps the locomotion and whole-body control setup consistent across the two manipulation configurations.

The robot receives visual and proprioceptive observations from a simulated head-mounted D435i camera and measurements of body motion and joint configuration. For tactile-enabled tasks, the contact-based model in Sec.~\ref{sec:hand_tactile_modeling} additionally generates hand tactile observations. These observation configurations support vision-based policy evaluation and the study of tactile feedback in dexterous manipulation.

\subsection{Simulation Demonstration Collection}

HumanoidDojo-Main provides the base teleoperation dataset, with approximately 2,000 trajectories across 40 tasks and about 50 demonstrations per task. Operators control the simulated G1 through SONIC using a PICO headset, two ankle trackers, and handheld VR controllers. Each trajectory records $640 \times 480$ RGB frames from a head-mounted camera, robot states, and SONIC motion tokens. For HumanoidDojo-Dex, we separately collect 50 demonstrations for each of four Wuji-hand tasks, recording the hand’s 20-DoF states and actions alongside the base observations. HumanoidDojo-Tac reuses these HumanoidDojo-Dex trajectories and demonstrations from four Dex3-1 tasks in HumanoidDojo-Main, adding hand-specific TacMaps computed from simulated contact geometry. These demonstrations provide the training data used to adapt the evaluated policies to the benchmark embodiment and task suite.

\section{Experiments}
\textbf{Evaluated Policies.}
We evaluate representative VLA and WAM policies, including $\pi_{0.5}$~\cite{pi05}, Fast-WAM~\cite{fastwam}, GR00T N1.7~\cite{grootn1}, $\Psi_0$~\cite{psi0}, XR-1~\cite{fan2026xr}, and Xiaomi-Robotics-1~\cite{team2026xiaomi}. We also evaluate an agentic policy based on  GPT-6-Astra~\cite{gpt6astra} on HumanoidDojo-Main to investigate an alternative approach to humanoid loco-manipulation. 

\textbf{Policy Setup.}
For each of the four evaluation settings, we jointly fine-tune a separate instance of each policy on demonstrations from all tasks for 40,000 steps, using a batch size of 128 for all policies except Xiaomi-Robotics-1, which uses a batch size of 64. All HumanoidDojo evaluations use SONIC as the low-level motion controller.

For the agentic policy, GPT-6-Astra processes visual observations, proprioception, and execution feedback to generate joint targets and base motion commands through structured tool calls. An inverse kinematics solver converts selected palm poses into
candidate arm joint configurations, while a decoupled whole-body controller\footnote{https://github.com/NVlabs/GR00T-WholeBodyControl} handles motion execution. The agent iteratively observes, acts, and replans throughout task
execution. To guide decision-making, we use GPT-6-Astra to extract conditional lessons from two expert trajectories per task, each
specifying appropriate actions under particular task conditions. These lessons are organized into experience graphs and retrieved
as context during execution to inform subsequent decisions.

\textbf{Evaluation Protocol.}
Each policy is evaluated over 20 episodes per task. For the three simulation-based settings, we report the success rate (SR, Equation \ref{eq:task_average_scores}) and average progress score (PS, Equation \ref{eq:task_average_scores}), which measure overall task completion and weighted stage-wise progress, respectively. For HumanoidDojo-Real, we report the SR for each task and the average across all four tasks.

\subsection{Main Benchmark Results}
\begin{table}[t]
\centering\small
\caption{\textbf{Policy performance across environments in HumanoidDojo-Main.} Each group reports success rate (SR) and average progress score (PS). The average spans all 40 tasks. Bold values indicate the best result in each environment.}
\label{tab:main_scene_results}
\setlength{\tabcolsep}{5pt}
\renewcommand{\arraystretch}{1.2}
\begin{tabular}{l*{10}{c}}
\toprule
\multirow{2}{*}{\textbf{Model}}
& \multicolumn{2}{c}{\textbf{Apartment}}
& \multicolumn{2}{c}{\textbf{Office}}
& \multicolumn{2}{c}{\textbf{Retail}}
& \multicolumn{2}{c}{\textbf{Industry}}
& \multicolumn{2}{c}{\textbf{Average}} \\
\cmidrule(lr){2-3}\cmidrule(lr){4-5}\cmidrule(lr){6-7}\cmidrule(lr){8-9}\cmidrule(lr){10-11}
& SR & PS & SR & PS & SR & PS & SR & PS & SR & PS \\
\midrule
Fast-WAM~\cite{fastwam}
& \textbf{34.5} & \textbf{41.9} & \textbf{22.5} & 33.8
& 22.5 & 29.7 & \textbf{28.5} & 47.2 & 27.0 & 38.1 \\
GR00T N1.7~\cite{grootn1}
& 0.5 & 1.8 & 3.0 & 11.8
& 0.5 & 6.2 & 3.5 & 10.7 & 1.9 & 7.6 \\
$\Psi_0$~\cite{psi0}
& 17.0 & 24.9 & 8.0 & 20.1
& 14.0 & 22.2 & 9.0 & 24.7 & 12.0 & 23.0 \\
XR-1~\cite{fan2026xr}
& 21.5 & 33.1 & 16.0 & 26.6
& 18.0 & 26.8 & 18.5 & 27.6 & 18.5 & 28.5 \\
$\pi_{0.5}$~\cite{pi05}
& 29.0 & 39.8 & 17.5 & 31.7
& 19.5 & 31.7 & 20.0 & 40.6 & 21.5 & 36.0 \\
Xiaomi-Robotics-1~\cite{team2026xiaomi}
& 30.0 & 37.6 & 21.5 & \textbf{35.1}
& \textbf{43.5} & \textbf{54.9} & 28.0 & \textbf{48.4}
& \textbf{30.8} & \textbf{44.0} \\
GPT-6-Astra~\cite{gpt6astra}
& 11.0 & 23.9 & 6.0 & 17.0
& 0.0 & 3.1 & 2.0 & 15.9 & 4.8 & 15.0 \\
\bottomrule
\end{tabular}
\end{table}

Based on the comparison results in Table~\ref{tab:main_scene_results}, we analyze the performance of the evaluated policies on HumanoidDojo-Main. Xiaomi-Robotics-1 achieves the optimal success rate of 30.8\%, followed by Fast-WAM at 27.0\% and $\pi_{0.5}$ at 21.5\%. XR-1 and $\Psi_0$ achieve success rates of 18.5\% and 12.0\%, respectively, while GR00T N1.7 only obtains 1.9\%. The GPT-6-Astra-based agentic 
policy achieves an average success rate of 4.8\%.  Despite substantial differences across policies, none achieves an average success rate above one-third. These results indicate that current policies remain limited in completing humanoid loco-manipulation tasks derived from practical workflows.

\textbf{Performance across Difficulty Levels.} As shown in Table~\ref{tab:main_difficulty_results}, the average success rate across the four environments decreases from 28.9\% on BLM to 18.4\% on ELM and further to 3.6\% on CLM. This decline is consistent across all four environments when averaged over the six policies, although individual models exhibit task-dependent variations. Progress scores generally follow the same trend, with a slight increase from BLM to ELM in Retail despite the lower success rate, suggesting that partial progress does not necessarily translate into complete task execution. CLM yields the lowest average success rates and progress scores in every environment, with no policy successfully completing an Office CLM task. These results highlight the persistent challenges of sustaining whole-body coordination across interdependent stages in long-horizon workflows.
\begin{table}[t]
\centering
\small
\caption{\textbf{Policy performance across environments and task difficulty levels in HumanoidDojo-Main.}
Each entry reports success rate / average progress score.
Bold values indicate the highest value for each metric in each column.
The last row averages the six models.}
\label{tab:main_difficulty_results}
\setlength{\tabcolsep}{3pt}
\resizebox{\textwidth}{!}{%
\begin{tabular}{l*{12}{c}}
\toprule
& \multicolumn{3}{c}{\textbf{Apartment}}
& \multicolumn{3}{c}{\textbf{Office}}
& \multicolumn{3}{c}{\textbf{Retail}}
& \multicolumn{3}{c}{\textbf{Industry}} \\
\cmidrule(lr){2-4}
\cmidrule(lr){5-7}
\cmidrule(lr){8-10}
\cmidrule(lr){11-13}
\textbf{Model}
& BLM & ELM & CLM
& BLM & ELM & CLM
& BLM & ELM & CLM
& BLM & ELM & CLM \\
\midrule
Fast-WAM
& \textbf{46.7}/54.1 & \textbf{39.0}/\textbf{45.1} & 5.0/15.5
& 30.0/31.4 & \textbf{27.0}/\textbf{43.2} & 0.0/14.1
& 13.3/16.5 & 34.0/41.6 & 7.5/19.6
& \textbf{61.7}/\textbf{66.6} & 20.0/42.5 & 0.0/30.0 \\
GR00T N1.7
& 0.0/0.0 & 1.0/3.6 & 0.0/0.0
& 8.3/9.6 & 1.0/13.0 & 0.0/12.0
& 1.7/14.4 & 0.0/1.9 & 0.0/4.3
& 0.0/6.4 & 7.0/15.1 & 0.0/6.2 \\
$\Psi_0$
& 18.3/21.8 & 22.0/34.8 & 2.5/4.9
& 20.0/23.6 & 4.0/18.7 & 0.0/18.1
& 23.3/25.8 & 14.0/22.9 & 0.0/15.2
& 15.0/23.1 & 8.0/28.3 & 2.5/18.0 \\
XR-1
& 35.0/46.8 & 19.0/32.5 & 7.5/13.9
& 26.7/28.1 & 16.0/27.5 & 0.0/22.0
& 33.3/36.5 & 15.0/25.8 & 2.5/14.8
& 43.3/50.2 & 11.0/20.9 & 0.0/10.5 \\
$\pi_{0.5}$
& 41.7/\textbf{57.7} & 25.0/33.7 & \textbf{20.0}/\textbf{27.9}
& 28.3/31.3 & 18.0/32.6 & \textbf{0.0}/\textbf{30.3}
& 33.3/37.4 & 19.0/35.8 & 0.0/12.9
& 28.3/36.9 & 18.0/46.1 & \textbf{12.5}/\textbf{32.6} \\
Xiaomi-Robotics-1
& 31.7/40.3 & 35.0/40.9 & 15.0/25.3
& \textbf{41.7}/\textbf{47.7} & 18.0/35.1 & 0.0/16.1
& \textbf{55.0}/\textbf{59.2} & \textbf{50.0}/\textbf{65.6} & \textbf{10.0}/\textbf{22.0}
& 56.7/65.7 & \textbf{21.0}/\textbf{46.2} & 2.5/27.6 \\
\midrule
\textbf{Average}
& 28.9/36.8 & 23.5/31.8 & 8.3/14.6
& 25.8/28.6 & 14.0/28.4 & 0.0/18.8
& 26.7/31.6 & 22.0/32.3 & 3.3/14.8
& 34.2/41.5 & 14.2/33.2 & 2.9/20.8 \\
\bottomrule
\end{tabular}%
}
\end{table}

\textbf{Performance across Environments.} Fast-WAM achieves the highest success rates in Apartment, Office, and Industry, reaching 34.5\%, 22.5\%, and 28.5\%, respectively. Xiaomi-Robotics-1 shows a pronounced advantage in Retail, achieving 43.5\% and exceeding the second-best policy by 21 percentage points. These differences suggest that performance on one set of tasks does not necessarily translate into comparable performance on others, highlighting the importance of evaluating policies across diverse manipulation requirements.

\textbf{Stage-wise Performance Analysis.} Success rate measures whether a policy completes an entire task but does not distinguish between failed episodes with little progress and those in which several stages have been completed. Progress scores capture this distinction by assigning credit for the weighted completion of stages. In Industry, Xiaomi-Robotics-1, Fast-WAM, and $\pi_{0.5}$ achieve progress scores of 48.4, 47.2, and 40.6, respectively, with corresponding success rates of 28.0\%, 28.5\%, and 20.0\%. Xiaomi-Robotics-1 also achieves higher progress scores than Fast-WAM in Office and Industry despite slightly lower success rates, illustrating how the two metrics capture different aspects of task execution. By retaining credit for completed stages even when an episode subsequently fails, progress scores help assess intermediate accomplishments in long-horizon tasks that binary success alone would overlook.

\begin{figure}[t]
  \centering
  \includegraphics[width=\textwidth]{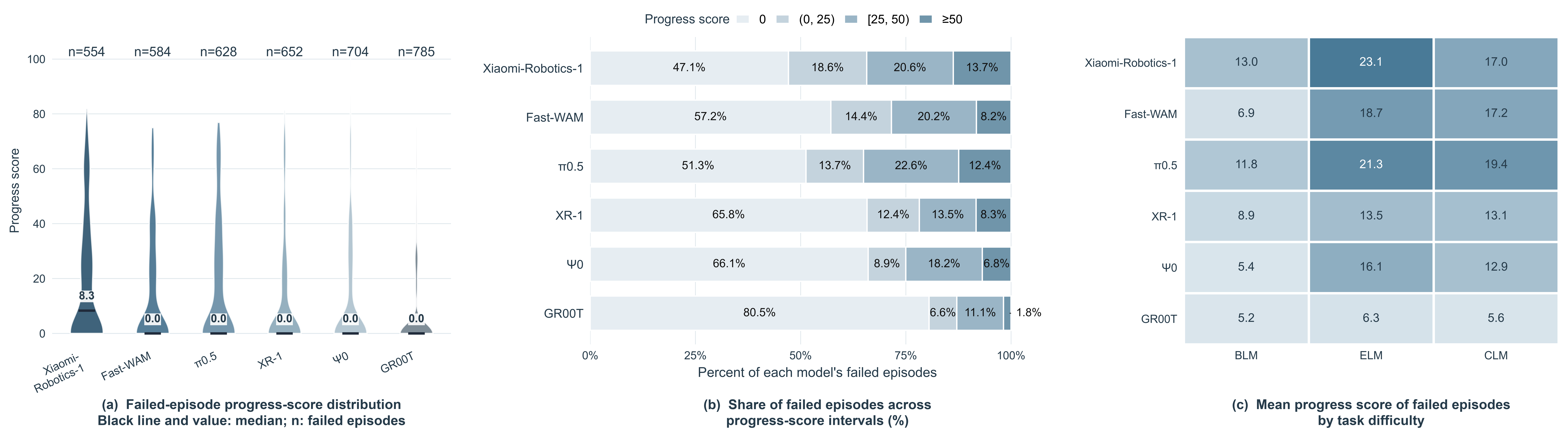}
  \caption{\textbf{Progress patterns in failed HumanoidDojo-Main episodes.}
  (a) Violin plots show the distribution of stage-weighted progress scores
  on a 0--100 scale across failed episodes for six policies; $n$ denotes the number of failed episodes. (b) Stacked bars show the percentage of each model's failed episodes in
  four score intervals: $0$, $(0,25)$, $[25,50)$, and $\geq 50$.
  Each bar totals 100\%. (c) Heatmap cells report the mean progress score of failed episodes
  at BLM, ELM, and CLM difficulty levels.}
  \label{fig:failure-progress}
\end{figure}

\begin{figure}[!htb]
    \centering
    \includegraphics[width=0.9\linewidth]{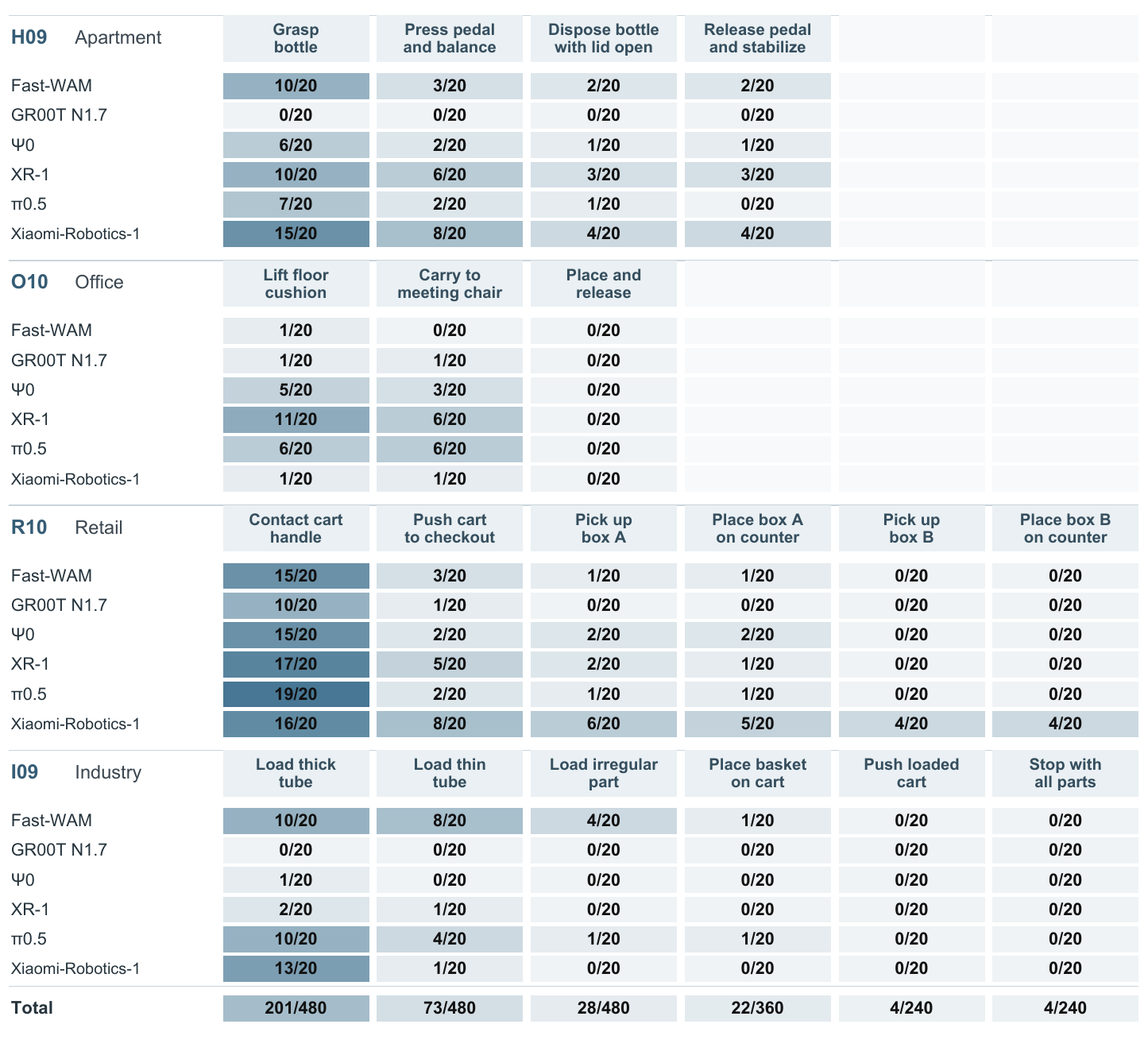}
    \caption{\textbf{Stage-wise failure analysis on four HumanoidDojo-Main CLM tasks.} Each cell reports the number of episodes in which the indicated stage and all preceding stages are successfully completed, out of 20 episodes per policy--task pair. Blank cells indicate stages that are not applicable to the corresponding task.}
    \label{fig:stage-wise-failure}
\end{figure}

\textbf{Stage-wise Failure Analysis.}
Figures~\ref{fig:failure-progress} and~\ref{fig:stage-wise-failure} reveal two distinct failure patterns: failure to achieve
initial progress and failure to sustain progress across subsequent stages. As shown in Figure~\ref{fig:failure-progress}(a), five of the six policies exhibit a median progress score of zero among failed episodes, with Xiaomi-Robotics-1 being the only exception (8.3). For GR00T N1.7, even the 75th percentile remains zero. Figure~\ref{fig:failure-progress}(b) further shows that
80.5\% of failed GR00T N1.7 episodes receive zero scores, and only 1.8\% achieve a progress score of at least 50,
compared with 47.1\% and 13.7\%, respectively, for Xiaomi-Robotics-1. Across all six policies, failed ELM episodes retain higher mean progress scores than failed BLM episodes (Figure~\ref{fig:failure-progress}(c)), illustrating the importance of distinguishing partial task completion from complete failure. However, achieving initial progress does not guarantee reliable subsequent execution. Across the four selected CLM tasks in Figure~\ref{fig:stage-wise-failure}, 201 of 480 episodes
(41.9\%) complete the first stage, whereas only 14 (2.9\%) complete the final stage. Consequently, 93.0\% of episodes
that complete the first stage fail to reach the final stage. For I09, the stage completion rate of Xiaomi-Robotics-1 decreases from 65\% at the first loading stage to 5\% at the second. For O10, XR-1 achieves 55\% completion on cushion pickup and 30\% on subsequent transport, yet none of the policies completes the placement stage. These results highlight the difficulty of sustaining task progress across interdependent stages, even when policies successfully initiate task execution.

\begin{figure}[t]
  \centering
  \includegraphics[width=0.9\textwidth]{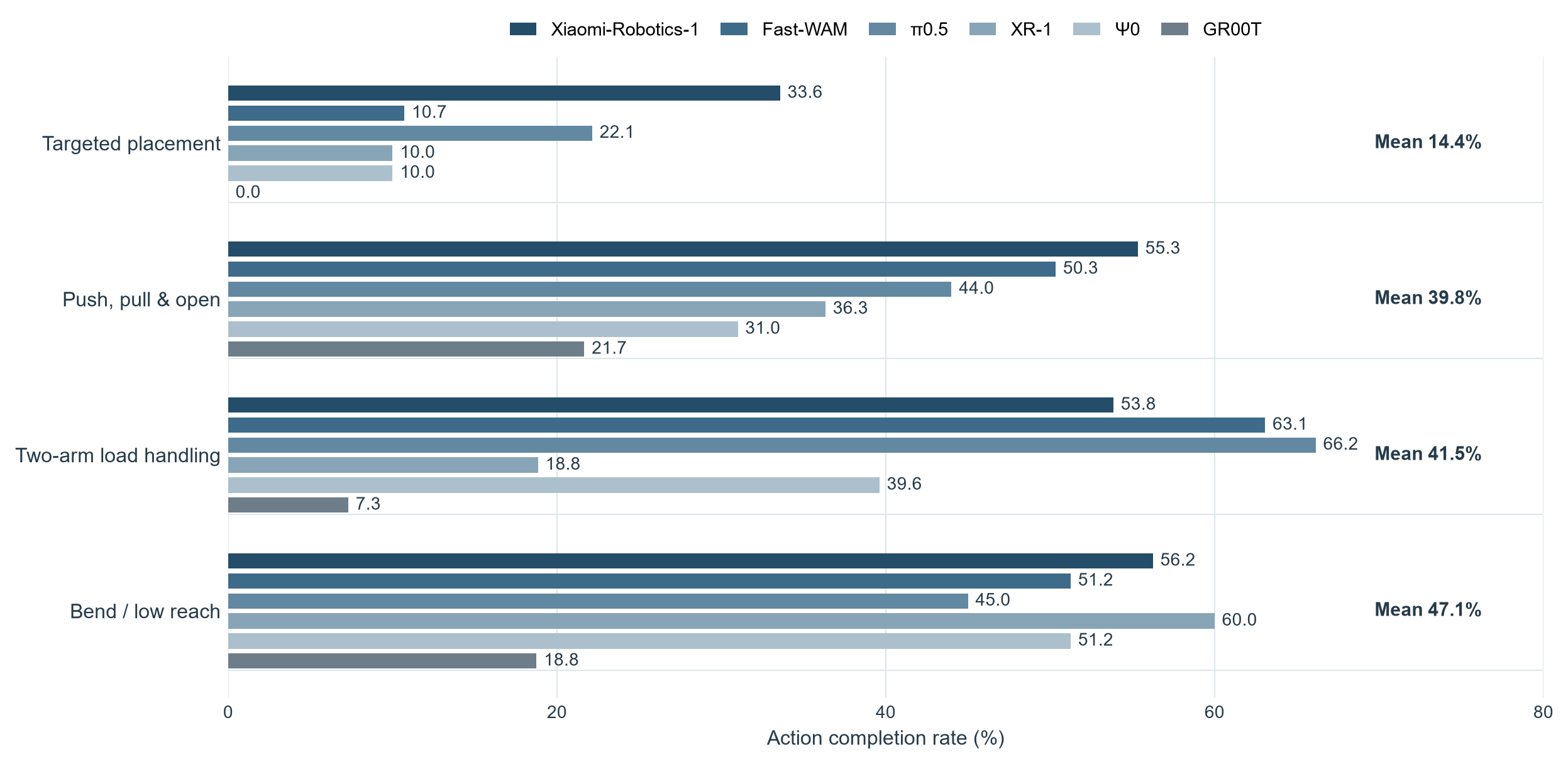}
  \caption{\textbf{Action completion rates across four whole-body manipulation categories.} Scoring stages across all tasks are grouped according to their manipulation requirements: bending or low reaching, bimanual load handling, pushing, pulling, or opening, and targeted placement. Each bar reports the mean completion rate of the corresponding stages over 20 episodes per policy--task pair.}
  \label{fig:action-completion}
\end{figure}

\textbf{Action-level Execution Analysis.}
To further characterize execution bottlenecks beyond stage progression, we examine policy performance across four
whole-body manipulation categories. As shown in Figure~\ref{fig:action-completion}, targeted placement exhibits the lowest mean completion rate across the six policies (14.4\%), substantially below pushing, pulling, or opening (39.8\%), bimanual load handling (41.5\%), and bending or low reaching (47.1\%). This disparity is consistently observed across individual policies: $\pi_{0.5}$ achieves 66.2\% on bimanual load handling but only 22.1\% on targeted placement; Xiaomi-Robotics-1 achieves 55.3\% on pushing, pulling, or opening but 33.6\% on targeted placement; and XR-1 achieves 60.0\% on bending or low reaching but only
10.0\% on targeted placement. Even Xiaomi-Robotics-1, which achieves the highest targeted placement completion rate, performs better across the other three categories. These results highlight precise object placement in confined and cluttered environments as a particularly challenging component of humanoid loco-manipulation. As placement often depends on successful completion of preceding stages, the observed performance gap reflects the combined challenges of precise physical interactions and sustained task progress across interdependent stages.

\textbf{Agentic Policy Evaluation.}
As shown in Table~\ref{tab:main_scene_results}, the GPT-6-Astra-based agentic policy achieves an average success rate of 4.8\% and a progress score of 15.0, with its best performance in the apartment. Although its overall success rate remains low, the agent makes partial progress on tasks across all four environments. These results highlight the potential of agentic policies for humanoid loco-manipulation while revealing a substantial gap in reliable task execution.

\begin{table}[htbp]
\centering
\small
\caption{\textbf{Execution efficiency on HumanoidDojo-Main.} Mean control steps and simulated time are computed over successful episodes only. Simulated time is calculated from the control-step count at a 50 Hz control rate.}
\label{tab:execution-efficiency-main}
\begin{tabular}{lrrr}
\toprule
\textbf{Policy} & \textbf{Successes / episodes$\uparrow$} & \textbf{Mean control steps$\downarrow$} & \textbf{Simulated time (s)$\downarrow$} \\
\midrule
Fast-WAM           & 216/800 & 2,538.4 & 50.8 \\
GR00T N1.7         &  15/800 & 2,545.8 & 50.9 \\
$\Psi_0$           &  96/800 & 2,501.3 & 50.0 \\
XR-1               & 148/800 & 1,930.5 & 38.6 \\
$\pi_{0.5}$        & 172/800 & \textbf{1,748.1} & \textbf{35.0} \\
Xiaomi-Robotics-1  & \textbf{246/800} & 2,135.1 & 42.7 \\
\bottomrule
\end{tabular}
\end{table}

\subsection{Execution Efficiency}
\label{sec:execution-efficiency}

Beyond task success and stage-wise progress, we evaluate execution efficiency by measuring the number of control steps required for successful task completion, as illustrated in Table \ref{tab:execution-efficiency-main}. All statistics are computed over successful episodes, with each control step corresponding to
0.02~s of simulated execution at 50~Hz. Across HumanoidDojo-Main, 893 of 4,800 episodes succeed, with a mean execution length of
2,170.5 control steps (43.4~s). Although Xiaomi-Robotics-1 achieves the highest success rate (246/800), $\pi_{0.5}$ exhibits the
shortest mean execution length (1,748.1 steps, 35.0~s), compared with 2,135.1 steps (42.7~s) for Xiaomi-Robotics-1. To account for
differences in task coverage, we further compare the 26 tasks on which both policies achieve at least one successful episode.
$\pi_{0.5}$ requires fewer control steps on 22 of these tasks, with an average task-level reduction of 791.8 steps (15.8~s). Overall, these results demonstrate that higher task completion reliability does not necessarily translate into shorter execution, highlighting the importance of evaluating both reliability and efficiency in long-horizon humanoid loco-manipulation.

\subsection{Whole-Body Dexterous Loco-Manipulation}
We evaluate six policies on the four HumanoidDojo-Dex tasks without tactile input (Table~\ref{tab:dex_results}). XR-1 achieves the highest average success rate (31.3\%), followed by $\pi_{0.5}$ (27.5\%) and Fast-WAM (22.5\%). These averages, however, conceal a sharp difference across tasks. S02 accounts for 63 of the 86 successful episodes across all six policies. Fast-WAM reaches 90.0\% on S02 but does not complete any other task. Even among the two skewer tasks, success is uneven: S01 and S02 both require grasping a bamboo shaft, yet yield 14 and 63 successes out of 120 trials each. Completing one skewer workflow therefore does not translate into reliable completion when the target and placement constraints change.

The limitations become more pronounced beyond skewer transfer. S03 requires the robot to carry two tools while walking and then coordinate them to sweep an object into a dustpan; it yields only eight successes in 120 trials. S04 requires a fingertip pinch followed by placement into a mug and yields just one success. XR-1 succeeds on three of the four tasks, but no policy performs reliably across skewer transfer, bimanual tool use, and fingertip placement. The main capability gap is consistent completion across these distinct forms of whole-body dexterous manipulation.

\begin{table}[h]
\centering\normalsize
\caption{\textbf{Policy performance with the five-fingered Wuji Hand on dexterous manipulation tasks in HumanoidDojo-Dex.} We report the success rate (SR) and stage-based progress score (PS) in the format SR / PS, with the last column showing the averages across all four tasks. Bold values indicate the highest value for each metric in each column.}
\label{tab:dex_results}
\setlength{\tabcolsep}{9pt}
\renewcommand{\arraystretch}{1.2}
\begin{tabular}{l*{4}{c}c}
\toprule
\textbf{Policy} & \textbf{S01} & \textbf{S02} & \textbf{S03} & \textbf{S04} & \textbf{Average} \\
\midrule
$\Psi_0$
& 5.0/15.3
& 50.0/55.3
& 5.0/31.3
& \textbf{5.0}/\textbf{16.2}
& 16.3/29.5 \\
XR-1
& 30.0/48.3
& 70.0/73.5
& \textbf{25.0}/48.7
& 0.0/11.8
& \textbf{31.3}/\textbf{45.6} \\
Fast-WAM
& 0.0/10.0
& \textbf{90.0}/\textbf{91.2}
& 0.0/0.0
& 0.0/4.1
& 22.5/26.3 \\
$\pi_{0.5}$
& \textbf{35.0}/\textbf{55.0}
& 75.0/77.9
& 0.0/14.7
& 0.0/11.8
& 27.5/39.9 \\
GR00T N1.7
& 0.0/4.5
& 0.0/0.0
& 0.0/0.0
& 0.0/0.0
& 0.0/1.1 \\
Xiaomi-Robotics-1
& 0.0/25.8
& 30.0/35.9
& 10.0/\textbf{57.4}
& 0.0/11.8
& 10.0/32.7 \\
\bottomrule
\end{tabular}
\end{table}

\subsection{Effect of Tactile Feedback on Dexterous Loco-Manipulation}
Tactile observations produce different outcomes across the two task groups (Table~\ref{tab:tac_results}). For each hand, we retrain all six policies on its four tasks with and without tactile input, using the corresponding demonstrations and the training protocol used for HumanoidDojo-Main and HumanoidDojo-Dex. Across six policies, the mean success rate increases from 8.1\% to 9.6\% on Dex3-1 tasks, while it decreases from 17.9\% to 11.9\% on Wuji-hand tasks. The Dex3-1 gain is concentrated in O03 and R06, where success rates rise from 6.7\% to 10.0\% and from
14.2\% to 18.3\%, respectively. Success rates decline slightly on I01 (from 10.0\% to 9.2\%) and H05 (from 1.7\% to 0.8\%).

The Wuji-hand decline is similarly concentrated in two tasks. Success rates fall from 11.7\% to 1.7\% on S01 and from 52.5\% to 40.0\% on S02. On S01, XR-1 drops from 30.0\% to 5.0\% and $\pi_{0.5}$ from 35.0\% to 0.0\%; on S02, $\Psi_0$ and Xiaomi-Robotics-1 each lose 30 percentage points. Gains on S03 for $\Psi_0$ and $\pi_{0.5}$ do not reverse this pattern. Current policies can benefit from tactile observations on selected interactions, but they do not retain reliable five-finger skewer manipulation under the tactile-conditioned setting. This is a concrete limitation for policies expected to combine tactile input with dexterous whole-body action across varied tasks. Integrating tactile feedback into humanoid loco-manipulation remains an open research challenge, for which HumanoidDojo-Tac provides a systematic testbed.

\begin{table}[t]
\centering\small
\caption{\textbf{Impact of tactile feedback on whole-body manipulation in HumanoidDojo-Tac.}
We report the success rate (SR) and stage-based progress score (PS) as
SR / PS. The average for each hand is computed across its four tasks.
Bold values indicate the highest value for each metric in each column,
including ties.}
\label{tab:tac_results}
\setlength{\tabcolsep}{3.5pt}
\resizebox{\textwidth}{!}{%
\begin{tabular}{ll*{10}{c}}
\toprule
\multirow{2}{*}{\textbf{Policy}} &
\multirow{2}{*}{\textbf{Tactile}} &
\multicolumn{5}{c}{\textbf{Dex3-1}} &
\multicolumn{5}{c}{\textbf{Wuji Hand}} \\
\cmidrule(lr){3-7}\cmidrule(lr){8-12}
& & \textbf{I01} & \textbf{H05} & \textbf{O03} & \textbf{R06} & \textbf{Avg.}
  & \textbf{S01} & \textbf{S02} & \textbf{S03} & \textbf{S04} & \textbf{Avg.} \\
\midrule
$\Psi_0$ & w/o
& 10.0/14.3 & \textbf{5.0}/\textbf{52.3}
& 20.0/20.0 & 20.0/23.8 & 13.8/27.6
& 5.0/15.3 & 50.0/55.3
& 5.0/31.3 & \textbf{5.0}/16.2 & 16.3/29.5 \\
$\Psi_0$ & w
& 0.0/8.6 & 0.0/39.1
& \textbf{30.0}/\textbf{30.0} & \textbf{50.0}/\textbf{61.4}
& \textbf{20.0}/\textbf{34.8}
& 5.0/13.5 & 20.0/32.9
& 10.0/32.1 & 0.0/14.4 & 8.8/23.2 \\
\midrule
XR-1 & w/o
& 10.0/11.4 & \textbf{5.0}/42.4
& 0.0/0.0 & 25.0/30.2 & 10.0/21.0
& 30.0/48.3 & 70.0/73.5
& \textbf{25.0}/48.7 & 0.0/11.8 & \textbf{31.3}/\textbf{45.6} \\
XR-1 & w
& 20.0/22.9 & \textbf{5.0}/16.8
& 0.0/0.0 & 20.0/26.7 & 11.3/16.6
& 5.0/34.8 & 70.0/73.5
& 5.0/30.3 & 0.0/\textbf{17.1} & 20.0/38.9 \\
\midrule
Fast-WAM & w/o
& \textbf{30.0}/\textbf{34.3} & 0.0/0.0
& 0.0/0.0 & 0.0/1.9 & 7.5/9.1
& 0.0/10.0 & \textbf{90.0}/\textbf{91.2}
& 0.0/0.0 & 0.0/4.1 & 22.5/26.3 \\
Fast-WAM & w
& 25.0/29.3 & 0.0/0.0
& 10.0/10.0 & 0.0/1.9 & 8.8/10.3
& 0.0/10.0 & 80.0/82.4
& 0.0/0.0 & 0.0/5.3 & 20.0/24.4 \\
\midrule
$\pi_{0.5}$ & w/o
& 5.0/10.7 & 0.0/0.0
& 20.0/20.0 & 20.0/39.5 & 11.3/17.6
& \textbf{35.0}/\textbf{55.0} & 75.0/77.9
& 0.0/14.7 & 0.0/11.8 & 27.5/39.9 \\
$\pi_{0.5}$ & w
& 5.0/6.4 & 0.0/0.0
& 20.0/20.0 & 20.0/21.9 & 11.3/12.1
& 0.0/19.0 & 70.0/73.5
& 15.0/\textbf{59.7} & 0.0/11.8 & 21.3/41.0 \\
\midrule
GR00T N1.7 & w/o
& 0.0/0.0 & 0.0/0.0
& 0.0/0.0 & 0.0/0.0 & 0.0/0.0
& 0.0/4.5 & 0.0/0.0
& 0.0/0.0 & 0.0/0.0 & 0.0/1.1 \\
GR00T N1.7 & w
& 0.0/0.0 & 0.0/0.0
& 0.0/0.0 & 0.0/0.0 & 0.0/0.0
& 0.0/0.0 & 0.0/0.0
& 0.0/0.0 & 0.0/0.0 & 0.0/0.0 \\
\midrule
Xiaomi-Robotics-1 & w/o
& 5.0/7.9 & 0.0/3.6
& 0.0/0.0 & 20.0/31.4 & 6.3/10.7
& 0.0/25.8 & 30.0/35.9
& 10.0/57.4 & 0.0/11.8 & 10.0/32.7 \\
Xiaomi-Robotics-1 & w
& 5.0/6.4 & 0.0/3.6
& 0.0/0.0 & 20.0/44.8 & 6.3/13.7
& 0.0/4.3 & 0.0/1.8
& 5.0/10.3 & 0.0/11.8 & 1.3/7.1 \\
\bottomrule
\end{tabular}%
}
\end{table}

\subsection{Real-World Evaluation}
\begin{table}[h]
\centering\normalsize
\caption{\textbf{Real-world evaluation on HumanoidDojo-Real.} We report the success rate (SR) for each task, with the last column showing the average across all four tasks.}
\label{tab:real_results}
\setlength{\tabcolsep}{9pt}
\renewcommand{\arraystretch}{1.2}
\begin{tabular}{l*{4}{c}c}
\toprule
\textbf{Policy} & \textbf{RW1} & \textbf{RW2} & \textbf{RW3} & \textbf{RW4} & \textbf{Average} \\
\midrule
$\pi_{0.5}$ & 20.0 & 0.0 & \textbf{60.0} & 0.0 & \textbf{20.0} \\
Xiaomi-Robotics-1 & \textbf{40.0} & \textbf{20.0} & 20.0 & 0.0 & \textbf{20.0} \\
XR-1 & 20.0 & 0.0 & \textbf{60.0} & 0.0 & \textbf{20.0} \\
$\Psi_0$ & 0.0 & \textbf{20.0} & 0.0 & \textbf{20.0} & 10.0 \\
GR00T N1.7 & 0.0 & 0.0 & 0.0 & 0.0 & 0.0 \\
\bottomrule
\end{tabular}
\end{table}

To assess policy capabilities beyond simulation, we evaluate five models on the four tasks in HumanoidDojo-Real. As shown in Table~\ref{tab:real_results}, $\pi_{0.5}$, Xiaomi-Robotics-1, and XR-1 achieve the highest average success rate of 20.0\%, followed by $\Psi_0$ at 10.0\%, while GR00T N1.7 records no successful trials. Despite their identical average success rates, the three leading models exhibit distinct task-level performance. $\pi_{0.5}$ and XR-1 both achieve 60.0\% success on foot-operated waste disposal (RW3) and 20.0\% on drawer retrieval (RW1), but do not succeed on the remaining tasks. Xiaomi-Robotics-1 achieves the highest success rate on RW1 (40.0\%) and succeeds on three of the four tasks, with 20.0\% success on both cushion transfer (RW2) and RW3. Notably, $\Psi_0$ is the only model to succeed on toy retrieval followed by basket lifting (RW4), achieving a success rate of 20.0\%, alongside 20.0\% on RW2. These results reveal complementary capabilities across models, with no single policy consistently outperforming the others across all tasks. The low overall success rates highlight the difficulty of reliable real-world whole-body manipulation, particularly for tasks involving posture transitions, articulated-object interactions, and coordinated execution across multiple stages.
\section{Future Work}
We plan to extend HumanoidDojo to a broader range of humanoid embodiments, whole-body controllers, and dexterous hand configurations, enabling systematic evaluation across hardware and control architectures. We also plan to incorporate richer sensory modalities and diversify task environments and practical workflows. Beyond the current single-room setting, we aim to introduce cross-room loco-manipulation tasks that require coordinated navigation and whole-body manipulation over extended horizons. These extensions will enable a more comprehensive evaluation of general-purpose humanoid policies.

\section{Conclusion}
We introduce HumanoidDojo, a comprehensive humanoid loco-manipulation benchmark with tasks derived directly from practical workflows, emphasizing whole-body coordination over long horizons. HumanoidDojo provides four evaluation settings covering general loco-manipulation, whole-body dexterous manipulation, tactile feedback, and real-world tasks, together with a fine-grained evaluation protocol that captures both task success and stage-wise progress. Extensive evaluations of VLA, WAM, and agentic policies reveal substantial limitations in current humanoid loco-manipulation capabilities. Across the six learned policies, the average success rate decreases from 28.9\% on BLM tasks to 3.6\% on CLM tasks, highlighting the challenges of jointly addressing long-horizon execution and whole-body coordination. Fine-grained failure analyses further reveal persistent difficulties in sustaining task progress across interdependent stages and achieving precise object placement in confined and cluttered environments. Our experiments also reveal uneven capabilities in dexterous manipulation, inconsistent benefits from tactile feedback, and limited success in real-world tasks. These findings point to a central challenge for future humanoid policies: sustaining whole-body coordination across interdependent stages of long-horizon tasks while satisfying physical constraints. We hope HumanoidDojo provides a foundation for developing and evaluating more capable and reliable humanoid policies.

\printbibliography[title={References}]
\clearpage
\appendix
\section*{Appendix}
\section{Task Inventory and Visualization}
\label{appendix:task&scene}

\begin{figure}[t]
    \centering
    \includegraphics[
        width=\textwidth,
        height=0.80\textheight,
        keepaspectratio
    ]{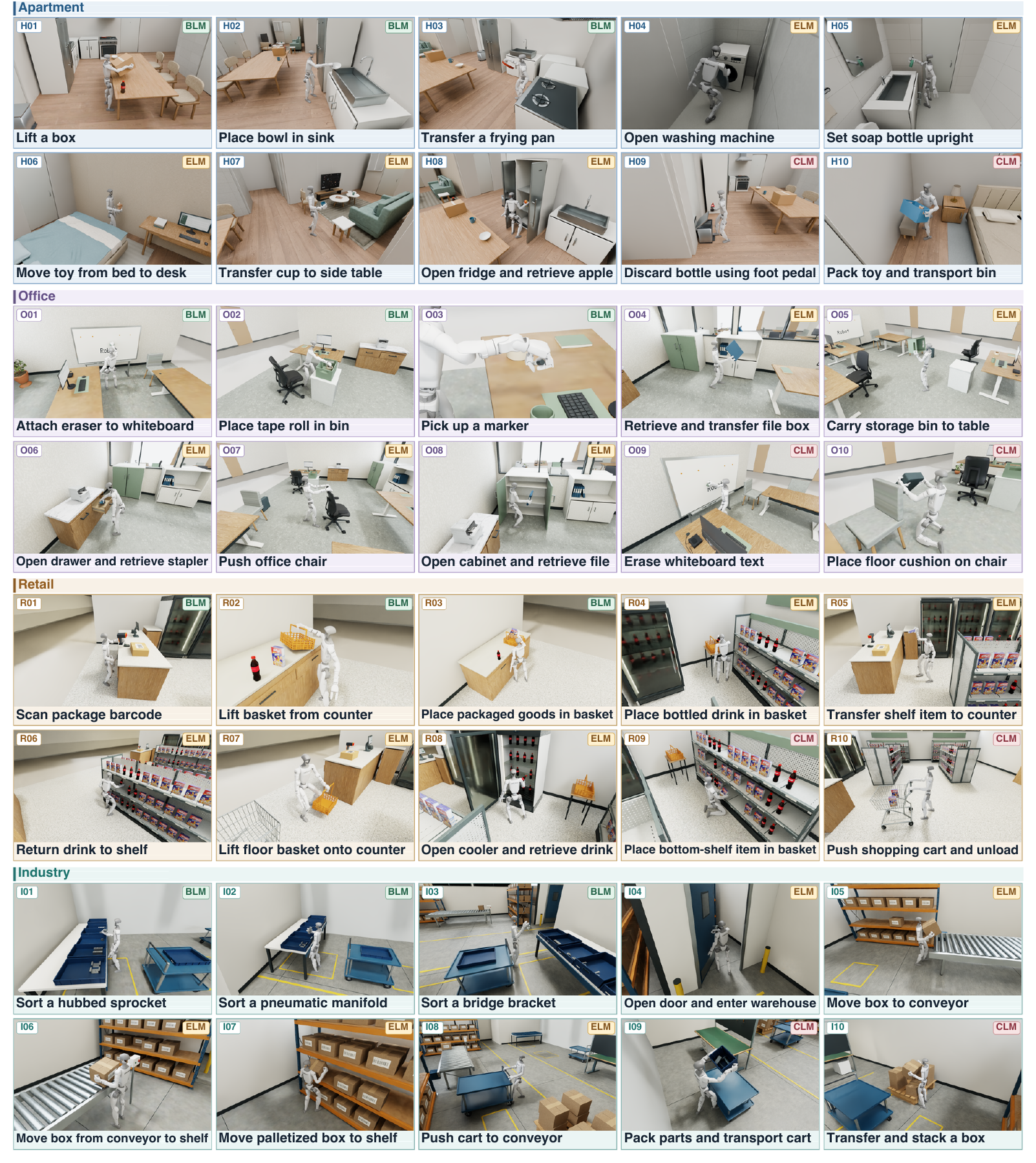}
    \caption{\textbf{HumanoidDojo-Main Task Overview.}
    The benchmark includes 40 loco-manipulation tasks
    across four realistic environments: apartment,
    office, retail store, and industrial facility.
    Tasks span three difficulty levels, covering
    diverse practical workflows with increasing
    demands on whole-body coordination and
    long-horizon execution.}
    \label{fig:task_overview}
\end{figure}

\begingroup
\ifdefined\DojoTaskTableWidth\else
  \newlength{\DojoTaskTableWidth}
\fi
\setlength{\DojoTaskTableWidth}{\linewidth}
\small
\setlength{\tabcolsep}{4pt}
\renewcommand{\arraystretch}{1.10}
\setlength{\LTleft}{0pt}
\setlength{\LTright}{0pt}
\setlength{\LTcapwidth}{\DojoTaskTableWidth}
\begin{longtable}{@{}
 >{\raggedright\arraybackslash}p{0.075\DojoTaskTableWidth}
 >{\raggedright\arraybackslash}p{\dimexpr0.685\DojoTaskTableWidth-8\tabcolsep\relax}
 >{\centering\arraybackslash}p{0.055\DojoTaskTableWidth}
 >{\centering\arraybackslash}p{0.055\DojoTaskTableWidth}
 >{\raggedleft\arraybackslash}p{0.13\DojoTaskTableWidth}
 @{}
}
\caption{\textbf{Humanoid-Main task inventory and stage scoring.} 40 tasks comprise 129 stages. Each stage contributes at most $100w_i=100d_i k_i/\sum_j d_j k_j$ points; the unrounded stage points sum to 100 within each task.}
\label{tab:humanoid_main}\\
\toprule
\textbf{ID / stage} & \textbf{Task / stage completion criterion}
 & $\boldsymbol{d_i}$ & $\boldsymbol{k_i}$ & \textbf{Max. pts.}\\
\midrule
\endfirsthead
\multicolumn{5}{@{}l@{}}{\textit{Table \thetable\ continued: Humanoid-Main task inventory and stage scoring}}\\[3pt]
\toprule
\textbf{ID / stage} & \textbf{Task / stage completion criterion}
 & $\boldsymbol{d_i}$ & $\boldsymbol{k_i}$ & \textbf{Max. pts.}\\
\midrule
\endhead
\midrule
\multicolumn{5}{@{}r@{}}{\footnotesize Continued on the next page.}\\
\endfoot
\bottomrule
\endlastfoot

\multicolumn{5}{@{}p{\DojoTaskTableWidth}@{}}{\rule{0pt}{13pt}\textbf{Humanoid-Main / Apartment}}\\*[3pt]
\multicolumn{5}{@{}l@{}}{\textit{Basic Loco-Manipulation (BLM)}}\\*[3pt]
\textbf{H01} & \textbf{Lift a cardboard box from the table.} & & & \\*[1pt]
\hspace{0.6em}1 & Establish a load-bearing hold with both arms. & 1 & 2 & \textbf{18.18} \\*[1pt]
\hspace{0.6em}2 & Lift the box fully clear of the table. & 2 & 3 & \textbf{54.55} \\*[1pt]
\hspace{0.6em}3 & Hold the box steadily in the air. & 1 & 3 & \textbf{27.27} \\[5pt]
\textbf{H02} & \textbf{Place a bowl from the table in the kitchen sink.} & & & \\*[1pt]
\hspace{0.6em}1 & Grasp and lift the bowl. & 1 & 2 & \textbf{28.57} \\*[1pt]
\hspace{0.6em}2 & Move it above the sink. & 1 & 2 & \textbf{28.57} \\*[1pt]
\hspace{0.6em}3 & Release it inside the sink and let it settle. & 1 & 3 & \textbf{42.86} \\[5pt]
\textbf{H03} & \textbf{Transfer a frying pan from the stove to the dining table behind the robot.} & & & \\*[1pt]
\hspace{0.6em}1 & Grasp the pan by its handle and lift it. & 1 & 2 & \textbf{22.22} \\*[1pt]
\hspace{0.6em}2 & Carry it to the dining table behind the robot. & 2 & 2 & \textbf{44.44} \\*[1pt]
\hspace{0.6em}3 & Set it down, release it, and verify that it remains stable for at least 1~s. & 1 & 3 & \textbf{33.33} \\[5pt]
\multicolumn{5}{@{}l@{}}{\textit{Extended Loco-Manipulation (ELM)}}\\*[3pt]
\textbf{H04} & \textbf{Bend down and open the washing-machine door.} & & & \\*[1pt]
\hspace{0.6em}1 & Bend down and grasp the door handle. & 2 & 2 & \textbf{25.00} \\*[1pt]
\hspace{0.6em}2 & Open the door along its hinge trajectory. & 3 & 3 & \textbf{56.25} \\*[1pt]
\hspace{0.6em}3 & Reach and maintain the required opening. & 1 & 3 & \textbf{18.75} \\[5pt]
\textbf{H05} & \textbf{Set a fallen soap bottle upright.} & & & \\*[1pt]
\hspace{0.6em}1 & Establish control of the bottle. & 1 & 2 & \textbf{18.18} \\*[1pt]
\hspace{0.6em}2 & Rotate the bottle upright. & 2 & 3 & \textbf{54.55} \\*[1pt]
\hspace{0.6em}3 & Set it on its base on the original surface and release it stably. & 1 & 3 & \textbf{27.27} \\[5pt]
\textbf{H06} & \textbf{Move the upright teddy bear from the bed to the adjacent table.} & & & \\*[1pt]
\hspace{0.6em}1 & Pick up the teddy bear from the bed. & 2 & 2 & \textbf{44.44} \\*[1pt]
\hspace{0.6em}2 & Move it to the adjacent table. & 1 & 2 & \textbf{22.22} \\*[1pt]
\hspace{0.6em}3 & Place and release it stably. & 1 & 3 & \textbf{33.33} \\[5pt]
\textbf{H07} & \textbf{Carry the cup from the dining table to the sofa side table.} & & & \\*[1pt]
\hspace{0.6em}1 & Grasp and lift the cup. & 1 & 2 & \textbf{22.22} \\*[1pt]
\hspace{0.6em}2 & Walk to the sofa side table while holding it. & 2 & 2 & \textbf{44.44} \\*[1pt]
\hspace{0.6em}3 & Place and release it on the side table and verify stability for at least 1~s. & 1 & 3 & \textbf{33.33} \\[5pt]
\textbf{H08} & \textbf{Open the refrigerator and transfer the apple to the sink.} & & & \\*[1pt]
\hspace{0.6em}1 & Open the refrigerator door. & 2 & 2 & \textbf{30.77} \\*[1pt]
\hspace{0.6em}2 & Grasp the apple and remove it from the refrigerator. & 2 & 2 & \textbf{30.77} \\*[1pt]
\hspace{0.6em}3 & Carry it to the sink. & 1 & 2 & \textbf{15.38} \\*[1pt]
\hspace{0.6em}4 & Release it inside the sink and let it settle. & 1 & 3 & \textbf{23.08} \\[5pt]
\multicolumn{5}{@{}l@{}}{\textit{Coupled Loco-Manipulation (CLM)}}\\*[3pt]
\textbf{H09} & \textbf{Use the foot pedal to discard a bottle in the trash bin.} & & & \\*[1pt]
\hspace{0.6em}1 & Pick up the bottle from the table. & 1 & 2 & \textbf{7.69} \\*[1pt]
\hspace{0.6em}2 & Press the pedal to open the lid while maintaining balance. & 3 & 3 & \textbf{34.62} \\*[1pt]
\hspace{0.6em}3 & Keep the lid open and deposit the bottle. & 3 & 3 & \textbf{34.62} \\*[1pt]
\hspace{0.6em}4 & Release the pedal, allow the mechanism to reset, and regain stability. & 2 & 3 & \textbf{23.08} \\[5pt]
\textbf{H10} & \textbf{Pack a teddy bear into a storage box and move the loaded box to the desk.} & & & \\*[1pt]
\hspace{0.6em}1 & Place the teddy bear from the left lamp table in the storage box on the stool. & 1 & 3 & \textbf{14.29} \\*[1pt]
\hspace{0.6em}2 & Lift the loaded box with both arms. & 3 & 2 & \textbf{28.57} \\*[1pt]
\hspace{0.6em}3 & Carry the loaded box to the desk. & 3 & 2 & \textbf{28.57} \\*[1pt]
\hspace{0.6em}4 & Set it down and release it, with the teddy bear retained and the box stable for at least 1~s. & 2 & 3 & \textbf{28.57} \\[5pt]
\addlinespace[5pt]
\multicolumn{5}{@{}p{\DojoTaskTableWidth}@{}}{\rule{0pt}{13pt}\textbf{Humanoid-Main / Office}}\\*[3pt]
\multicolumn{5}{@{}l@{}}{\textit{Basic Loco-Manipulation (BLM)}}\\*[3pt]
\textbf{O01} & \textbf{Attach a magnetic eraser to the whiteboard.} & & & \\*[1pt]
\hspace{0.6em}1 & Pick up and orient the eraser. & 1 & 2 & \textbf{18.18} \\*[1pt]
\hspace{0.6em}2 & Bring it into contact with the board and establish magnetic attachment. & 2 & 3 & \textbf{54.55} \\*[1pt]
\hspace{0.6em}3 & Withdraw the hand and verify that the eraser remains attached. & 1 & 3 & \textbf{27.27} \\[5pt]
\textbf{O02} & \textbf{Place the tabletop tape roll in the storage basket.} & & & \\*[1pt]
\hspace{0.6em}1 & Grasp and lift the tape roll. & 1 & 2 & \textbf{28.57} \\*[1pt]
\hspace{0.6em}2 & Move it to the basket opening. & 1 & 2 & \textbf{28.57} \\*[1pt]
\hspace{0.6em}3 & Release it inside the basket and let it settle. & 1 & 3 & \textbf{42.86} \\[5pt]
\textbf{O03} & \textbf{Pick up and hold the tabletop marker.} & & & \\*[1pt]
\hspace{0.6em}1 & Grasp the marker, lift it at least 3 cm clear of the table, and hold it unsupported by the environment for at least 0.5~s. & 2 & 2 & \textbf{100.00} \\[5pt]
\multicolumn{5}{@{}l@{}}{\textit{Extended Loco-Manipulation (ELM)}}\\*[3pt]
\textbf{O04} & \textbf{Extract a leaning file box and place it on desk S01.} & & & \\*[1pt]
\hspace{0.6em}1 & Grasp the leaning file box. & 2 & 2 & \textbf{30.77} \\*[1pt]
\hspace{0.6em}2 & Slide it out of its slot and move it toward desk S01. & 3 & 2 & \textbf{46.15} \\*[1pt]
\hspace{0.6em}3 & Place and release it stably on the desk. & 1 & 3 & \textbf{23.08} \\[5pt]
\textbf{O05} & \textbf{Carry a storage basket from the drawer cabinet to the meeting table.} & & & \\*[1pt]
\hspace{0.6em}1 & Lift the basket from the cabinet with both hands. & 2 & 2 & \textbf{28.57} \\*[1pt]
\hspace{0.6em}2 & Carry it to the meeting table surrounded by three green chairs. & 2 & 2 & \textbf{28.57} \\*[1pt]
\hspace{0.6em}3 & Release it with the tabletop supporting the basket and verify stability for at least 1~s. & 2 & 3 & \textbf{42.86} \\[5pt]
\textbf{O06} & \textbf{Open the right drawer of the printer cabinet and retrieve the large stapler.} & & & \\*[1pt]
\hspace{0.6em}1 & Pull the right drawer open by at least 24 cm. & 2 & 2 & \textbf{36.36} \\*[1pt]
\hspace{0.6em}2 & Grasp the large stapler and remove it completely. & 2 & 2 & \textbf{36.36} \\*[1pt]
\hspace{0.6em}3 & Hold it steadily outside the drawer for at least 1~s without environmental support. & 1 & 3 & \textbf{27.27} \\[5pt]
\textbf{O07} & \textbf{Push a wheeled office chair from the window-side workstation to another desk.} & & & \\*[1pt]
\hspace{0.6em}1 & Establish pushing contact and move the chair out of the workstation. & 2 & 2 & \textbf{28.57} \\*[1pt]
\hspace{0.6em}2 & Turn and push it to the designated desk. & 2 & 2 & \textbf{28.57} \\*[1pt]
\hspace{0.6em}3 & Decelerate and bring it to a stable stop in the target area. & 2 & 3 & \textbf{42.86} \\[5pt]
\textbf{O08} & \textbf{Open the filing cabinet and remove a file box with one hand.} & & & \\*[1pt]
\hspace{0.6em}1 & Open the cabinet door far enough to access the box. & 2 & 2 & \textbf{18.18} \\*[1pt]
\hspace{0.6em}2 & Grasp and extract the box with one hand. & 3 & 3 & \textbf{40.91} \\*[1pt]
\hspace{0.6em}3 & Hold it fully outside the cabinet with the same hand for at least 1~s without environmental support. & 3 & 3 & \textbf{40.91} \\[5pt]
\multicolumn{5}{@{}l@{}}{\textit{Coupled Loco-Manipulation (CLM)}}\\*[3pt]
\textbf{O09} & \textbf{Erase the word ``Robot'' from the whiteboard.} & & & \\*[1pt]
\hspace{0.6em}1 & Pick up the eraser. & 1 & 2 & \textbf{11.76} \\*[1pt]
\hspace{0.6em}2 & Orient it and establish effective wiping contact. & 3 & 2 & \textbf{35.29} \\*[1pt]
\hspace{0.6em}3 & Erase the word and verify that the remaining marks are below the specified threshold. & 3 & 3 & \textbf{52.94} \\[5pt]
\textbf{O10} & \textbf{Place the lightweight floor cushion on the meeting chair.} & & & \\*[1pt]
\hspace{0.6em}1 & Bend down and pick up the cushion. & 2 & 2 & \textbf{44.44} \\*[1pt]
\hspace{0.6em}2 & Move it to the meeting chair. & 1 & 2 & \textbf{22.22} \\*[1pt]
\hspace{0.6em}3 & Place and release it stably on the seat. & 1 & 3 & \textbf{33.33} \\[5pt]
\addlinespace[5pt]
\multicolumn{5}{@{}p{\DojoTaskTableWidth}@{}}{\rule{0pt}{13pt}\textbf{Humanoid-Main / Retail}}\\*[3pt]
\multicolumn{5}{@{}l@{}}{\textit{Basic Loco-Manipulation (BLM)}}\\*[3pt]
\textbf{R01} & \textbf{Scan the barcode on top of the package.} & & & \\*[1pt]
\hspace{0.6em}1 & Obtain the first valid optical hit on the target barcode. The hit is latched for the episode. & 2 & 3 & \textbf{100.00} \\[5pt]
\textbf{R02} & \textbf{Lift and hold the shopping basket.} & & & \\*[1pt]
\hspace{0.6em}1 & Grasp the basket handle. & 1 & 2 & \textbf{25.00} \\*[1pt]
\hspace{0.6em}2 & Lift the entire basket clear of its supporting surface. & 1 & 3 & \textbf{37.50} \\*[1pt]
\hspace{0.6em}3 & Hold the basket steadily in the air. & 1 & 3 & \textbf{37.50} \\[5pt]
\textbf{R03} & \textbf{Place a boxed product from the counter in the adjacent shopping basket.} & & & \\*[1pt]
\hspace{0.6em}1 & Grasp and lift the product. & 1 & 2 & \textbf{28.57} \\*[1pt]
\hspace{0.6em}2 & Move it to the adjacent basket. & 1 & 2 & \textbf{28.57} \\*[1pt]
\hspace{0.6em}3 & Release it inside the basket and let it settle. & 1 & 3 & \textbf{42.86} \\[5pt]
\multicolumn{5}{@{}l@{}}{\textit{Extended Loco-Manipulation (ELM)}}\\*[3pt]
\textbf{R04} & \textbf{Place a bottled drink from the shelf in the adjacent shopping basket.} & & & \\*[1pt]
\hspace{0.6em}1 & Grasp the bottle and remove it from the shelf. & 2 & 2 & \textbf{44.44} \\*[1pt]
\hspace{0.6em}2 & Move it to the adjacent basket. & 1 & 2 & \textbf{22.22} \\*[1pt]
\hspace{0.6em}3 & Release it inside the basket and let it settle. & 1 & 3 & \textbf{33.33} \\[5pt]
\textbf{R05} & \textbf{Transfer a boxed product from the shelf near the checkout to the checkout counter.} & & & \\*[1pt]
\hspace{0.6em}1 & Extract the designated box from the shelf. & 2 & 2 & \textbf{36.36} \\*[1pt]
\hspace{0.6em}2 & Turn and carry it to the checkout. & 2 & 2 & \textbf{36.36} \\*[1pt]
\hspace{0.6em}3 & Place and release it stably on the counter. & 1 & 3 & \textbf{27.27} \\[5pt]
\textbf{R06} & \textbf{Return a drink from the counter to a reserved shelf slot behind the robot.} & & & \\*[1pt]
\hspace{0.6em}1 & Pick up the drink from the counter. & 1 & 2 & \textbf{9.52} \\*[1pt]
\hspace{0.6em}2 & Turn and carry it to the rear shelf. & 2 & 2 & \textbf{19.05} \\*[1pt]
\hspace{0.6em}3 & Align it with the reserved slot. & 3 & 2 & \textbf{28.57} \\*[1pt]
\hspace{0.6em}4 & Place and release it stably without knocking adjacent products off the shelf. & 3 & 3 & \textbf{42.86} \\[5pt]
\textbf{R07} & \textbf{Bend down to lift a shopping basket from the floor and place it on the checkout counter.} & & & \\*[1pt]
\hspace{0.6em}1 & Grasp the handle at floor level. & 2 & 2 & \textbf{17.39} \\*[1pt]
\hspace{0.6em}2 & Lift the basket clear of the floor. & 3 & 2 & \textbf{26.09} \\*[1pt]
\hspace{0.6em}3 & Carry it to the checkout counter. & 2 & 2 & \textbf{17.39} \\*[1pt]
\hspace{0.6em}4 & Raise it to counter height, release it with the countertop supporting its base, and verify stability for at least 1~s. & 3 & 3 & \textbf{39.13} \\[5pt]
\textbf{R08} & \textbf{Open the cooler and transfer a bottled drink to the counter.} & & & \\*[1pt]
\hspace{0.6em}1 & Grasp the handle and open the cooler door. & 2 & 2 & \textbf{23.53} \\*[1pt]
\hspace{0.6em}2 & Grasp the bottle and remove it completely. & 3 & 2 & \textbf{35.29} \\*[1pt]
\hspace{0.6em}3 & Carry it to the designated counter. & 2 & 2 & \textbf{23.53} \\*[1pt]
\hspace{0.6em}4 & Place and release it stably. & 1 & 3 & \textbf{17.65} \\[5pt]
\multicolumn{5}{@{}l@{}}{\textit{Coupled Loco-Manipulation (CLM)}}\\*[3pt]
\textbf{R09} & \textbf{Move a boxed product from the bottom shelf to the shopping basket by the wall.} & & & \\*[1pt]
\hspace{0.6em}1 & Bend down, grasp the product, and remove it from the bottom shelf. & 3 & 2 & \textbf{37.50} \\*[1pt]
\hspace{0.6em}2 & Rise and carry it to the basket by the wall. & 2 & 2 & \textbf{25.00} \\*[1pt]
\hspace{0.6em}3 & Release it inside the basket and let it settle. & 2 & 3 & \textbf{37.50} \\[5pt]
\textbf{R10} & \textbf{Push the shopping cart to the checkout and unload two boxed products onto the counter.} & & & \\*[1pt]
\hspace{0.6em}1 & Establish control of the cart handle. & 3 & 2 & \textbf{14.29} \\*[1pt]
\hspace{0.6em}2 & Push the cart to the checkout docking area. & 4 & 3 & \textbf{28.57} \\*[1pt]
\hspace{0.6em}3 & Remove box A completely from the cart basket. & 3 & 2 & \textbf{14.29} \\*[1pt]
\hspace{0.6em}4 & Release box A on the designated countertop and verify stability for at least 1~s. & 2 & 3 & \textbf{14.29} \\*[1pt]
\hspace{0.6em}5 & Remove box B completely from the cart basket. & 3 & 2 & \textbf{14.29} \\*[1pt]
\hspace{0.6em}6 & Release box B on the designated countertop and verify stability for at least 1~s. & 2 & 3 & \textbf{14.29} \\[5pt]
\addlinespace[5pt]
\multicolumn{5}{@{}p{\DojoTaskTableWidth}@{}}{\rule{0pt}{13pt}\textbf{Humanoid-Main / Industrial Facility}}\\*[3pt]
\multicolumn{5}{@{}l@{}}{\textit{Basic Loco-Manipulation (BLM)}}\\*[3pt]
\textbf{I01} & \textbf{Transfer a hubbed sprocket to the receiving bin on the adjacent cart.} & & & \\*[1pt]
\hspace{0.6em}1 & Extract one hubbed sprocket from its parts bin. & 1 & 2 & \textbf{28.57} \\*[1pt]
\hspace{0.6em}2 & Move the selected sprocket to the cart's receiving bin. & 1 & 2 & \textbf{28.57} \\*[1pt]
\hspace{0.6em}3 & Release it inside the bin and verify stability for at least 1~s. & 1 & 3 & \textbf{42.86} \\[5pt]
\textbf{I02} & \textbf{Transfer a pneumatic manifold to the receiving bin on the adjacent cart.} & & & \\*[1pt]
\hspace{0.6em}1 & Extract one multi-port pneumatic manifold from its parts bin. & 1 & 2 & \textbf{28.57} \\*[1pt]
\hspace{0.6em}2 & Move the selected manifold to the cart's receiving bin. & 1 & 2 & \textbf{28.57} \\*[1pt]
\hspace{0.6em}3 & Release it inside the bin and verify stability for at least 1~s. & 1 & 3 & \textbf{42.86} \\[5pt]
\textbf{I03} & \textbf{Transfer a bridge bracket to the receiving bin on the adjacent cart.} & & & \\*[1pt]
\hspace{0.6em}1 & Extract one bridge bracket from its parts bin. & 1 & 2 & \textbf{28.57} \\*[1pt]
\hspace{0.6em}2 & Move the selected bracket to the cart's receiving bin. & 1 & 2 & \textbf{28.57} \\*[1pt]
\hspace{0.6em}3 & Release it inside the bin and verify stability for at least 1~s. & 1 & 3 & \textbf{42.86} \\[5pt]
\multicolumn{5}{@{}l@{}}{\textit{Extended Loco-Manipulation (ELM)}}\\*[3pt]
\textbf{I04} & \textbf{Open the door and enter the warehouse.} & & & \\*[1pt]
\hspace{0.6em}1 & Grasp the handle and open the door far enough to pass through. & 2 & 2 & \textbf{25.00} \\*[1pt]
\hspace{0.6em}2 & Move through the doorway under control. & 3 & 3 & \textbf{56.25} \\*[1pt]
\hspace{0.6em}3 & Bring the whole body into the warehouse and stabilize. & 1 & 3 & \textbf{18.75} \\[5pt]
\textbf{I05} & \textbf{Carry a cardboard box from the shelf to the conveyor.} & & & \\*[1pt]
\hspace{0.6em}1 & Lift the box off the shelf with both arms without using handles. & 2 & 3 & \textbf{37.50} \\*[1pt]
\hspace{0.6em}2 & Carry it to the conveyor. & 2 & 2 & \textbf{25.00} \\*[1pt]
\hspace{0.6em}3 & Release it on the belt and verify support. & 2 & 3 & \textbf{37.50} \\[5pt]
\textbf{I06} & \textbf{Move a medium cardboard box from the right side of the conveyor to a reserved shelf slot.} & & & \\*[1pt]
\hspace{0.6em}1 & Lift the box from the conveyor with both arms without using handles. & 2 & 3 & \textbf{24.00} \\*[1pt]
\hspace{0.6em}2 & Carry it to the shelving unit on the right. & 2 & 2 & \textbf{16.00} \\*[1pt]
\hspace{0.6em}3 & Align it with the reserved slot on the second tier and insert it. & 3 & 3 & \textbf{36.00} \\*[1pt]
\hspace{0.6em}4 & Release it and verify support by the shelf. & 2 & 3 & \textbf{24.00} \\[5pt]
\textbf{I07} & \textbf{Move a medium cardboard box from the upper pallet stack to the shelf.} & & & \\*[1pt]
\hspace{0.6em}1 & Lift the designated box with both arms without using handles or toppling neighboring boxes. & 3 & 3 & \textbf{40.91} \\*[1pt]
\hspace{0.6em}2 & Carry the box to the shelf. & 2 & 2 & \textbf{18.18} \\*[1pt]
\hspace{0.6em}3 & Place and release it stably. & 3 & 3 & \textbf{40.91} \\[5pt]
\textbf{I08} & \textbf{Push a four-wheeled cart to the area beside the conveyor.} & & & \\*[1pt]
\hspace{0.6em}1 & Grasp the handle and establish control. & 1 & 2 & \textbf{16.67} \\*[1pt]
\hspace{0.6em}2 & Push and steer the cart to the designated area beside the conveyor. & 2 & 2 & \textbf{33.33} \\*[1pt]
\hspace{0.6em}3 & Bring it to a stable stop in the target area. & 2 & 3 & \textbf{50.00} \\[5pt]
\multicolumn{5}{@{}l@{}}{\textit{Coupled Loco-Manipulation (CLM)}}\\*[3pt]
\textbf{I09} & \textbf{Load three parts into a basket and transport it on a two-tier cart.} & & & \\*[1pt]
\hspace{0.6em}1 & Place the thick tubular part in the basket. & 1 & 3 & \textbf{8.33} \\*[1pt]
\hspace{0.6em}2 & Place the thin tubular part in the basket. & 2 & 3 & \textbf{16.67} \\*[1pt]
\hspace{0.6em}3 & Place the irregular part in the basket. & 2 & 3 & \textbf{16.67} \\*[1pt]
\hspace{0.6em}4 & Place the loaded basket on the upper deck of the cart. & 3 & 3 & \textbf{25.00} \\*[1pt]
\hspace{0.6em}5 & Grasp the handle and push the loaded cart. & 3 & 2 & \textbf{16.67} \\*[1pt]
\hspace{0.6em}6 & Stop beside the parts table with the basket and all three parts retained. & 2 & 3 & \textbf{16.67} \\[5pt]
\textbf{I10} & \textbf{Move a medium cardboard box from the left end of the conveyor to the designated top-tier pallet slot.} & & & \\*[1pt]
\hspace{0.6em}1 & Lift the designated box clear of the conveyor with both arms. & 3 & 3 & \textbf{40.91} \\*[1pt]
\hspace{0.6em}2 & Carry it above the upper-right pallet slot, offset by 10 cm toward the top edge in the top-down view. & 2 & 2 & \textbf{18.18} \\*[1pt]
\hspace{0.6em}3 & Release it with support from the underlying box and verify stability for at least 1~s. & 3 & 3 & \textbf{40.91} \\[5pt]
\end{longtable}
\vspace{-4pt}

\par\medskip
\begin{longtable}{@{}
 >{\raggedright\arraybackslash}p{0.075\DojoTaskTableWidth}
 >{\raggedright\arraybackslash}p{\dimexpr0.685\DojoTaskTableWidth-8\tabcolsep\relax}
 >{\centering\arraybackslash}p{0.055\DojoTaskTableWidth}
 >{\centering\arraybackslash}p{0.055\DojoTaskTableWidth}
 >{\raggedleft\arraybackslash}p{0.13\DojoTaskTableWidth}
 @{}
}
\caption{\textbf{Humanoid-Dex task inventory and stage scoring.} 4 tasks comprise 12 stages. Each stage contributes at most $100w_i=100d_i k_i/\sum_j d_j k_j$ points; the unrounded stage points sum to 100 within each task.}
\label{tab:humanoid_dex}\\
\toprule
\textbf{ID / stage} & \textbf{Task / stage completion criterion}
 & $\boldsymbol{d_i}$ & $\boldsymbol{k_i}$ & \textbf{Max. pts.}\\
\midrule
\endfirsthead
\multicolumn{5}{@{}l@{}}{\textit{Table \thetable\ continued: Humanoid-Dex task inventory and stage scoring}}\\[3pt]
\toprule
\textbf{ID / stage} & \textbf{Task / stage completion criterion}
 & $\boldsymbol{d_i}$ & $\boldsymbol{k_i}$ & \textbf{Max. pts.}\\
\midrule
\endhead
\midrule
\multicolumn{5}{@{}r@{}}{\footnotesize Continued on the next page.}\\
\endfoot
\bottomrule
\endlastfoot

\multicolumn{5}{@{}p{\DojoTaskTableWidth}@{}}{\rule{0pt}{13pt}\textbf{Humanoid-Dex / Store}}\\*[3pt]
\textbf{S01} & \textbf{Transfer the designated beef meatball skewer from the oden cooker to the red paper cup.} & & & \\*[1pt]
\hspace{0.6em}1 & Approach the operating side and face the cooker for 0.3~s. & 1 & 2 & \textbf{10.00} \\*[1pt]
\hspace{0.6em}2 & Lift the skewer by its bamboo shaft and hold it clear of external support for 0.5~s. & 3 & 3 & \textbf{45.00} \\*[1pt]
\hspace{0.6em}3 & Release the skewer with all three meatballs inside the cup and the cup's base or inner wall supporting the skewer. & 3 & 3 & \textbf{45.00} \\[5pt]
\textbf{S02} & \textbf{Transfer the rightmost sausage skewer, as seen from the operating side of the grill, to the foil tray.} & & & \\*[1pt]
\hspace{0.6em}1 & Approach the operating side and face the grill for 0.3~s. & 1 & 2 & \textbf{11.76} \\*[1pt]
\hspace{0.6em}2 & Lift the skewer by its bamboo shaft and hold it clear of external support for 0.5~s. & 3 & 3 & \textbf{52.94} \\*[1pt]
\hspace{0.6em}3 & Release the skewer with the entire sausage inside the tray and supported by the tray floor. & 2 & 3 & \textbf{35.29} \\[5pt]
\textbf{S03} & \textbf{Use a hand broom and dustpan to sweep the crumpled paper ball from the white tabletop into the dustpan.} & & & \\*[1pt]
\hspace{0.6em}1 & Grasp the dustpan handle with the left hand and the broom handle with the right. Hold both tools clear of external support for 0.5~s. & 2 & 2 & \textbf{21.05} \\*[1pt]
\hspace{0.6em}2 & Carry both tools to the white table and face the paper ball's starting position for 0.3~s. & 3 & 2 & \textbf{31.58} \\*[1pt]
\hspace{0.6em}3 & Use the broom to sweep the ball over the dustpan's front lip. Keep both tools under control while the ball rests fully inside the pan, supported by its floor, for 0.5~s. & 3 & 3 & \textbf{47.37} \\[5pt]
\textbf{S04} & \textbf{Transfer the sugar cube from the bowl into the coffee mug.} & & & \\*[1pt]
\hspace{0.6em}1 & Approach the staff side of the counter and face the sugar bowl and mug for 0.1~s. & 1 & 2 & \textbf{11.76} \\*[1pt]
\hspace{0.6em}2 & Lift the cube and hold it in the same hand, clear of external support, for 0.5~s. & 3 & 3 & \textbf{52.94} \\*[1pt]
\hspace{0.6em}3 & Release the cube fully inside the mug with the mug bottom supporting it. & 2 & 3 & \textbf{35.29} \\[5pt]
\end{longtable}
\vspace{-4pt}

\par\medskip
\begin{longtable}{@{}
 >{\raggedright\arraybackslash}p{0.075\DojoTaskTableWidth}
 >{\raggedright\arraybackslash}p{\dimexpr0.685\DojoTaskTableWidth-8\tabcolsep\relax}
 >{\centering\arraybackslash}p{0.055\DojoTaskTableWidth}
 >{\centering\arraybackslash}p{0.055\DojoTaskTableWidth}
 >{\raggedleft\arraybackslash}p{0.13\DojoTaskTableWidth}
 @{}
}
\caption{\textbf{Humanoid-Tac task inventory and stage scoring.} 8 selected tasks comprise 23 stages. These tasks are also included in Humanoid-Main or Humanoid-Dex; their stage criteria and weights are retained. Each stage contributes at most $100w_i=100d_i k_i/\sum_j d_j k_j$ points; the unrounded stage points sum to 100 within each task.}
\label{tab:humanoid_tac}\\
\toprule
\textbf{ID / stage} & \textbf{Task / stage completion criterion}
 & $\boldsymbol{d_i}$ & $\boldsymbol{k_i}$ & \textbf{Max. pts.}\\
\midrule
\endfirsthead
\multicolumn{5}{@{}l@{}}{\textit{Table \thetable\ continued: Humanoid-Tac task inventory and stage scoring}}\\[3pt]
\toprule
\textbf{ID / stage} & \textbf{Task / stage completion criterion}
 & $\boldsymbol{d_i}$ & $\boldsymbol{k_i}$ & \textbf{Max. pts.}\\
\midrule
\endhead
\midrule
\multicolumn{5}{@{}r@{}}{\footnotesize Continued on the next page.}\\
\endfoot
\bottomrule
\endlastfoot

\multicolumn{5}{@{}p{\DojoTaskTableWidth}@{}}{\rule{0pt}{13pt}\textbf{Humanoid-Tac / Industrial Facility}}\\*[3pt]
\textbf{I01} & \textbf{Transfer a hubbed sprocket to the receiving bin on the adjacent cart.} & & & \\*[1pt]
\hspace{0.6em}1 & Extract one hubbed sprocket from its parts bin. & 1 & 2 & \textbf{28.57} \\*[1pt]
\hspace{0.6em}2 & Move the selected sprocket to the cart's receiving bin. & 1 & 2 & \textbf{28.57} \\*[1pt]
\hspace{0.6em}3 & Release it inside the bin and verify stability for at least 1~s. & 1 & 3 & \textbf{42.86} \\[5pt]
\addlinespace[5pt]
\multicolumn{5}{@{}p{\DojoTaskTableWidth}@{}}{\rule{0pt}{13pt}\textbf{Humanoid-Tac / Apartment}}\\*[3pt]
\textbf{H05} & \textbf{Set a fallen soap bottle upright.} & & & \\*[1pt]
\hspace{0.6em}1 & Establish control of the bottle. & 1 & 2 & \textbf{18.18} \\*[1pt]
\hspace{0.6em}2 & Rotate the bottle upright. & 2 & 3 & \textbf{54.55} \\*[1pt]
\hspace{0.6em}3 & Set it on its base on the original surface and release it stably. & 1 & 3 & \textbf{27.27} \\[5pt]
\addlinespace[5pt]
\multicolumn{5}{@{}p{\DojoTaskTableWidth}@{}}{\rule{0pt}{13pt}\textbf{Humanoid-Tac / Office}}\\*[3pt]
\textbf{O03} & \textbf{Pick up and hold the tabletop marker.} & & & \\*[1pt]
\hspace{0.6em}1 & Grasp the marker, lift it at least 3 cm clear of the table, and hold it unsupported by the environment for at least 0.5~s. & 2 & 2 & \textbf{100.00} \\[5pt]
\addlinespace[5pt]
\multicolumn{5}{@{}p{\DojoTaskTableWidth}@{}}{\rule{0pt}{13pt}\textbf{Humanoid-Tac / Retail}}\\*[3pt]
\textbf{R06} & \textbf{Return a drink from the counter to a reserved shelf slot behind the robot.} & & & \\*[1pt]
\hspace{0.6em}1 & Pick up the drink from the counter. & 1 & 2 & \textbf{9.52} \\*[1pt]
\hspace{0.6em}2 & Turn and carry it to the rear shelf. & 2 & 2 & \textbf{19.05} \\*[1pt]
\hspace{0.6em}3 & Align it with the reserved slot. & 3 & 2 & \textbf{28.57} \\*[1pt]
\hspace{0.6em}4 & Place and release it stably without knocking adjacent products off the shelf. & 3 & 3 & \textbf{42.86} \\[5pt]
\addlinespace[5pt]
\multicolumn{5}{@{}p{\DojoTaskTableWidth}@{}}{\rule{0pt}{13pt}\textbf{Humanoid-Tac / Store}}\\*[3pt]
\textbf{S01} & \textbf{Transfer the designated beef meatball skewer from the oden cooker to the red paper cup.} & & & \\*[1pt]
\hspace{0.6em}1 & Approach the operating side and face the cooker for 0.3~s. & 1 & 2 & \textbf{10.00} \\*[1pt]
\hspace{0.6em}2 & Lift the skewer by its bamboo shaft and hold it clear of external support for 0.5~s. & 3 & 3 & \textbf{45.00} \\*[1pt]
\hspace{0.6em}3 & Release the skewer with all three meatballs inside the cup and the cup's base or inner wall supporting the skewer. & 3 & 3 & \textbf{45.00} \\[5pt]
\textbf{S02} & \textbf{Transfer the rightmost sausage skewer, as seen from the operating side of the grill, to the foil tray.} & & & \\*[1pt]
\hspace{0.6em}1 & Approach the operating side and face the grill for 0.3~s. & 1 & 2 & \textbf{11.76} \\*[1pt]
\hspace{0.6em}2 & Lift the skewer by its bamboo shaft and hold it clear of external support for 0.5~s. & 3 & 3 & \textbf{52.94} \\*[1pt]
\hspace{0.6em}3 & Release the skewer with the entire sausage inside the tray and supported by the tray floor. & 2 & 3 & \textbf{35.29} \\[5pt]
\textbf{S03} & \textbf{Use a hand broom and dustpan to sweep the crumpled paper ball from the white tabletop into the dustpan.} & & & \\*[1pt]
\hspace{0.6em}1 & Grasp the dustpan handle with the left hand and the broom handle with the right. Hold both tools clear of external support for 0.5~s. & 2 & 2 & \textbf{21.05} \\*[1pt]
\hspace{0.6em}2 & Carry both tools to the white table and face the paper ball's starting position for 0.3~s. & 3 & 2 & \textbf{31.58} \\*[1pt]
\hspace{0.6em}3 & Use the broom to sweep the ball over the dustpan's front lip. Keep both tools under control while the ball rests fully inside the pan, supported by its floor, for 0.5~s. & 3 & 3 & \textbf{47.37} \\[5pt]
\textbf{S04} & \textbf{Transfer the sugar cube from the bowl into the coffee mug.} & & & \\*[1pt]
\hspace{0.6em}1 & Approach the staff side of the counter and face the sugar bowl and mug for 0.1~s. & 1 & 2 & \textbf{11.76} \\*[1pt]
\hspace{0.6em}2 & Lift the cube and hold it in the same hand, clear of external support, for 0.5~s. & 3 & 3 & \textbf{52.94} \\*[1pt]
\hspace{0.6em}3 & Release the cube fully inside the mug with the mug bottom supporting it. & 2 & 3 & \textbf{35.29} \\[5pt]
\end{longtable}
\vspace{-4pt}
\endgroup
\begingroup
\ifdefined\DojoTaskTableWidth\else
  \newlength{\DojoTaskTableWidth}
\fi
\setlength{\DojoTaskTableWidth}{\linewidth}
\small
\setlength{\tabcolsep}{4pt}
\renewcommand{\arraystretch}{1.10}
\setlength{\LTleft}{0pt}
\setlength{\LTright}{0pt}
\setlength{\LTcapwidth}{\DojoTaskTableWidth}
\captionsetup{justification=raggedright,singlelinecheck=false}
\begin{longtable}{@{}
 >{\raggedright\arraybackslash}p{0.075\DojoTaskTableWidth}
 >{\raggedright\arraybackslash}p{\dimexpr0.685\DojoTaskTableWidth-8\tabcolsep\relax}
 >{\centering\arraybackslash}p{0.055\DojoTaskTableWidth}
 >{\centering\arraybackslash}p{0.055\DojoTaskTableWidth}
 >{\raggedleft\arraybackslash}p{0.13\DojoTaskTableWidth}
 @{}
}
\caption{\textbf{HumanoidDojo-Real task inventory.} Real-world experiments evaluate success rate only.}
\label{tab:dojo_real_tasks}\\
\toprule
\textbf{ID} & \textbf{Task}
 & $\boldsymbol{d_i}$ & $\boldsymbol{k_i}$ & \textbf{Max. pts.}\\
\midrule
\textbf{RW1} & \textbf{Retrieve a toy from the drawer.} & -- & -- & -- \\[5pt]
\textbf{RW2} & \textbf{Pick up a cushion from the table and place it on the chair.} & -- & -- & -- \\[5pt]
\textbf{RW3} & \textbf{Pick up a bottle from the table and discard it in the trash bin.} & -- & -- & -- \\[5pt]
\textbf{RW4} & \textbf{Retrieve a toy while kneeling, place it in the basket on the table, and lift the loaded basket.} & -- & -- & -- \\[5pt]
\bottomrule
\end{longtable}
\endgroup

\section{Supplementary Experimental Results}

\begingroup\small
\setlength{\tabcolsep}{9pt}
\renewcommand{\arraystretch}{1.15}
\begin{longtable}{l*{7}{c}}
\caption{HumanoidDojo-Main results for each task. Each entry reports the average success rate (SR) and stage-based progress score (PS) as SR / PS.} \label{tab:main_task_results}\\
\toprule
\textbf{Task} & \textbf{Fast-WAM} & \textbf{GR00T N1.7} & \textbf{$\Psi_0$} & \textbf{XR-1} & \textbf{$\pi_{0.5}$} & \textbf{Xiaomi-Robotics-1} & \textbf{GPT-6-Astra} \\
\midrule
\endfirsthead
\toprule
\textbf{Task} & \textbf{Fast-WAM} & \textbf{GR00T N1.7} & \textbf{$\Psi_0$} & \textbf{XR-1} & \textbf{$\pi_{0.5}$} & \textbf{Xiaomi-Robotics-1} & \textbf{GPT-6-Astra} \\
\midrule
\endhead 
\multicolumn{8}{l}{\textbf{Apartment}} \\
H01 & 95.0/95.0 & 0.0/0.0 & 50.0/52.7 & 35.0/40.5 & 75.0/81.4 & 45.0/45.9 & 50.0/59.1 \\
H02 & 5.0/5.0 & 0.0/0.0 & 5.0/5.0 & 60.0/64.3 & 40.0/60.7 & 45.0/47.9 & 40.0/54.3 \\
H03 & 40.0/62.2 & 0.0/0.0 & 0.0/7.8 & 10.0/35.6 & 10.0/31.1 & 5.0/27.2 & 10.0/18.9 \\
H04 & 90.0/90.0 & 5.0/16.3 & 75.0/78.8 & 55.0/65.3 & 65.0/66.3 & 100.0/100.0 & 10.0/32.5\\
H05 & 5.0/20.5 & 0.0/1.8 & 10.0/57.3 & 10.0/40.0 & 10.0/35.5 & 25.0/36.8 & 0.0/23.6 \\
H06 & 75.0/79.4 & 0.0/0.0 & 20.0/28.9 & 15.0/30.6 & 40.0/51.1 & 30.0/30.0 & 0.0/8.9 \\
H07 & 0.0/4.4 & 0.0/0.0 & 0.0/1.1 & 0.0/5.6 & 0.0/1.1 & 0.0/6.7  & 0.0/8.9\\
H08 & 25.0/31.2 & 0.0/0.0 & 5.0/8.1 & 15.0/21.2 & 10.0/14.6 & 20.0/30.8 & 0.0/30.8\\
H09 & 10.0/16.0 & 0.0/0.0 & 5.0/9.8 & 15.0/26.4 & 0.0/7.9 & 20.0/33.5 & 0.0/1.5\\
H10 & 0.0/15.0 & 0.0/0.0 & 0.0/0.0 & 0.0/1.4 & 40.0/47.9 & 10.0/17.1 & 0.0/0.0\\
\addlinespace[2pt]
\multicolumn{8}{l}{\textbf{Office}} \\  
O01 & 55.0/55.0 & 15.0/15.9 & 15.0/18.6 & 45.0/45.0 & 45.0/46.8 & 65.0/69.6 & 0.0/0.0\\
O02 & 35.0/39.3 & 10.0/12.9 & 35.0/42.1 & 35.0/39.3 & 20.0/27.1 & 60.0/73.6 & 0.0/24.3\\
O03 & 0.0/0.0 & 0.0/0.0 & 10.0/10.0 & 0.0/0.0 & 20.0/20.0 & 0.0/0.0 & 0.0/0.0\\
O04 & 70.0/76.2 & 0.0/13.9 & 15.0/38.1 & 50.0/66.9 & 15.0/28.9 & 25.0/47.3 & 0.0/30.8\\
O05 & 5.0/13.6 & 0.0/12.9 & 5.0/13.6 & 0.0/12.9 & 10.0/28.6 & 5.0/12.1 & 0.0/28.6\\
O06 & 0.0/50.9 & 0.0/7.3 & 0.0/16.4 & 0.0/12.7 & 0.0/18.2 & 0.0/36.4 & 0.0/0.0\\
O07 & 50.0/57.1 & 5.0/17.9 & 0.0/20.0 & 30.0/38.6 & 55.0/70.7 & 60.0/61.4 & 60.0/71.4\\
O08 & 10.0/18.2 & 0.0/13.0 & 0.0/5.5 & 0.0/6.4 & 10.0/16.4 & 0.0/18.2 & 0.0/14.5\\
O09 & 0.0/25.9 & 0.0/20.6 & 0.0/21.8 & 0.0/12.9 & 0.0/40.6 & 0.0/28.8 & 0.0/0.0\\
O10 & 0.0/2.2 & 0.0/3.3 & 0.0/14.4 & 0.0/31.1 & 0.0/20.0 & 0.0/3.3 & 0.0/0.0\\
\addlinespace[2pt]
\multicolumn{8}{l}{\textbf{Retail}} \\ 
R01 & 15.0/15.0 & 5.0/5.0 & 30.0/30.0 & 60.0/60.0 & 55.0/55.0 & 65.0/65.0 & 0.0/0.0\\
R02 & 20.0/28.1 & 0.0/36.9 & 30.0/34.4 & 40.0/49.4 & 25.0/34.4 & 60.0/62.5 & 0.0/4.4\\
R03 & 5.0/6.4 & 0.0/1.4 & 10.0/12.9 & 0.0/0.0 & 20.0/22.9 & 40.0/50.0 & 0.0/0.0\\
R04 & 45.0/59.4 & 0.0/0.0 & 20.0/22.2 & 0.0/22.2 & 5.0/39.4 & 65.0/75.0 & 0.0/11.1\\
R05 & 40.0/40.0 & 0.0/0.0 & 15.0/16.8 & 10.0/10.0 & 30.0/39.1 & 80.0/83.6 & 0.0/0.0\\
R06 & 20.0/23.3 & 0.0/1.4 & 5.0/24.1 & 25.0/36.0 & 20.0/36.2 & 35.0/64.1 & 0.0/0.0\\
R07 & 65.0/74.1 & 0.0/4.8 & 30.0/45.9 & 40.0/58.3 & 40.0/64.1 & 70.0/85.2 & 0.0/0.0\\
R08 & 0.0/11.2 & 0.0/3.5 & 0.0/5.3 & 0.0/2.4 & 0.0/0.0 & 0.0/20.0 & 0.0/15.6\\
R09 & 15.0/21.3 & 0.0/0.0 & 0.0/12.5 & 5.0/8.1 & 0.0/0.0 & 0.0/7.5 & 0.0/0.0\\
R10 & 0.0/17.9 & 0.0/8.6 & 0.0/17.9 & 0.0/21.4 & 0.0/25.7 & 20.0/36.4 & 0.0/0.0\\
\multicolumn{8}{l}{\textbf{Industry}} \\ 
I01 & 50.0/51.4 & 0.0/0.0 & 0.0/2.9 & 20.0/20.0 & 20.0/22.9 & 30.0/40.0 & 0.0/0.0\\
I02 & 55.0/62.1 & 0.0/4.3 & 25.0/42.1 & 50.0/62.1 & 45.0/52.1 & 75.0/82.1 & 0.0/0.0\\
I03 & 80.0/86.4 & 0.0/15.0 & 20.0/24.3 & 60.0/68.6 & 20.0/35.7 & 65.0/75.0 & 0.0/5.7\\
I04 & 55.0/63.8 & 35.0/45.0 & 35.0/40.0 & 50.0/63.8 & 65.0/88.8 & 80.0/83.8 & 20.0/80.0\\
I05 & 0.0/38.8 & 0.0/3.8 & 0.0/28.1 & 0.0/9.4 & 0.0/36.9 & 0.0/37.5 & 0.0/22.5\\
I06 & 5.0/29.4 & 0.0/7.2 & 0.0/18.0 & 0.0/6.0 & 0.0/33.4 & 10.0/36.6 & 0.0/21.6\\
I07 & 40.0/64.6 & 0.0/10.2 & 5.0/38.6 & 5.0/11.1 & 25.0/54.6 & 15.0/56.6 & 0.0/12.3\\
I08 & 0.0/15.8 & 0.0/9.2 & 0.0/16.7 & 0.0/14.2 & 0.0/16.7 & 0.0/16.7 & 0.0/16.7\\
I09 & 0.0/16.3 & 0.0/0.0 & 0.0/0.4 & 0.0/6.7 & 0.0/12.9 & 0.0/6.3 & 0.0/0.0\\
I10 & 0.0/43.6 & 0.0/12.3 & 5.0/35.5 & 0.0/14.3 & 25.0/52.3 & 5.0/48.9 & 0.0/0.0\\
\bottomrule
\end{longtable}
\endgroup
\end{document}